\documentclass{midl} 
\usepackage{graphicx}
\usepackage{ragged2e} 
\usepackage[nolist]{acronym}
\usepackage{mwe} 
\jmlrvolume{-- Under Review}
\jmlryear{2027}
\jmlrworkshop{Full Paper -- MIDL 2027 submission}
\editors{Under Review for MIDL 2027}
\usepackage{booktabs}
\usepackage{multirow}
\usepackage{pifont} 
\newcommand{\cmark}{\ding{51}}
\newcommand{\xmark}{\ding{55}}
\usepackage{makecell}
\usepackage{microtype}
\makeatletter
\newcommand{\blfootnote}[1]{%
  \begingroup
  \renewcommand{\thefootnote}{}%
  \renewcommand{\@makefntext}[1]{\noindent##1}%
  \footnote{#1}%
  \addtocounter{footnote}{-1}%
  \endgroup
}
\makeatother

\title{Decoding JEPAs in Ultrasound Imaging}
\usepackage{algorithm}
\usepackage{arydshln}
\usepackage{algpseudocode}

\midlauthor{\Name{Marina Crespo-Aguirre\nametag{$^{1}$}}\footnote{Corresponding Author}\orcid{0000-0002-2885-5364}\Email{marina.crespoaguirre@unibas.ch} \\
\Name{Simon Böhi\nametag{$^{1}$}} \Email\\
\Name{Paul Fischer\nametag{$^{1}$}} \\
\Name{Julia E. Vogt\nametag{$^{2}$}} \\
\Name{Thomas M. Sutter\nametag{$^{2}$}} \\
\Name{Ece Ozkan\nametag{$^{1}$}}\orcid{0000-0002-9889-6348} \\
\addr $^{1}$ Department of Biomedical Engineering, University of Basel, Switzerland \\
\addr $^{2}$ Department of Computer Science, ETH Zürich, Switzerland
}
\begin{document}

\maketitle

\begin{acronym}[JEPA]
  \acro{US}{Ultrasound}
  \acro{SSL}{Self-Supervised Learning}
  \acro{MRI}{Magnetic Resonance Imaging}
  \acro{CT}{Computed Tomography}
  \acro{state-of-the-art}{State of the Art}
  \acro{MAE}{Masked Autoencoding}
  \acro{EHR}{Electronic Health Record}
  \acro{MIM}{masked image modeling}
  \acro{URA}{Uniform Random Distribution}
  \acro{JEPA}{Joint Embedding Predictive Architectures}
  \acro{ViT}{Vision Transformer}
  \acro{AUROC}{Area Under the Receiver Operating characteristic Curve}
  \acro{MIM}{Masked Image Modelling}
\end{acronym}

\begin{abstract}
\acf{US} is a routinely acquired imaging modality in the clinical practice, due to its low cost, portability and non-invasive technology.
However, US-based clinical decision-making relies on fine-grained visual features, that can be degraded by speckle and acquisition-dependent artifacts (i.e. depth attenuation, acoustic shadowing, and blur). 
Traditional self-supervised image methods such as Masked Autoencoders (MAEs) learn robust image representations from only a few image patches, but they rely solely on pixel-based reconstruction, learning redundant low-level features and remaining sensitive to pixel-level noise. In contrast, Joint Embedding predictive architectures (JEPAs) prioritize learning higher level representations by predicting directly in the latent space, but they overlook low-level spatial details, limiting the encoder's ability to capture subtle visual patterns that are crucial for an accurate diagnosis.
In this work we propose \textbf{Dec\acs{JEPA}}, a \textbf{Dec}oded-\textbf{JEPA} pretraining framework, that combines latent-space prediction with pixel-level reconstruction, enhancing the attention to fine-grained visual information, while retaining the benefits of latent-based learning. 
Moreover, we extend pretraining with a spectral-masking data augmentation strategy, that injects robustness and generalization to the encoder. By aligning the representations of corrupted regions with high quality target regions, we enhance the encoder's capabilities to decode structure from noise. 
On external datasets, our method achieves the strongest overall performance among the evaluated methods under similar architecture size, and remains competitive with larger state-of-the-art baselines. Under simulated acquisition artifacts, our approach achieves the highest overall performance, with the largest gains observed under severe corruptions. These findings highlight the potential of combining pixel-level reconstruction and latent-space prediction to improve the discriminative capabilities, and corruption robustness of ultrasound image representations.
\blfootnote{Code and checkpoints will be available upon acceptance at \url{https://github.com/mcrespo-a/DecJEPA.git}}
\end{abstract}

\section{Introduction}
\acf{US} imaging is routinely used across a wide range of clinical workflows, given its non-ionizing nature, portability, and relatively low cost, unlike other imaging modalities~\citep{klibanov2015ultrasound}. Its fast acquisition and valuable soft-tissue contrast enable real-time visualization and assessment of the dynamics and mechanical properties of soft tissue, making ultrasound particularly suitable for the detection and characterization of lesions (e.g., breast tumors and thyroid nodules) \citep{nicolaou2007ultrasound}.

Malignancy assessment in \acs{US} imaging commonly relies on the interpretation of visual sonographic features, such as lesion shape, margins, and echotexture \cite{hooley2013}. These features, however, are frequently degraded by acquisition-dependent artifacts, making image interpretation highly operator-dependent and prone to inter-observer variability \citep{baad2017clinical,burckhardt1978speckle}.
Moreover, substantial domain gaps arise across US images acquired with different transducers and protocols; therefore, building robust models typically requires large-scale, multi-center labeled datasets.
State-of-the-art approaches increasingly rely on \acf{SSL} to learn transferable representations from large-scale unlabeled datasets \citep{jiao2024usfm, kang2025urfm, bohi2026beyond,munim2026echojepa, megahed2026usf}. 
Among image-based \acs{SSL} strategies, masked auto-encoding (MAE) is one of the most widely adopted paradigms~\citep{he2022masked}, in which the network learns semantic understanding by reconstructing masked image regions, from a small subset of visible patches. 
Latent-based learning approaches, in contrast, rely on objectives that operate directly on the model's representation space \citep{chen2020simple,zhou2021ibot, caron2021emerging, lecun2022path}. 
Joint Embedding Predictive Architectures (JEPAs)~\citep{lecun2022path} are one example of such latent-based SSL paradigms; in which the network learns to predict target representations from visible context regions~\citep{assran2023self}. 
Because their objective is defined in the latent space, JEPAs are not required to reproduce pixel-level detail, prioritizing the learning of higher-level semantic representations instead \citep{mur2026v, drexel2026predictability}.
In US imaging, diagnostic features such as lesion margins frequently reside at higher frequency bands, together with other non-informative artifacts, such as random noise~\citep{liu2022high}. We hypothesize that relying solely on MAE pretraining would encourage the encoder to faithfully capture pixel-level information in its learned latent space, at the expense of increasing its sensitivity to these artifacts~\citep{balestriero2024learning}. In contrast, \acs{JEPA}-pretraining would promote robustness to high-frequency artifacts, at the expense of preserving low-level details that are crucial to identify malignant samples~\citep{mur2026v}. A natural question arises: Is it possible to leverage the advantages of both pretraining objectives?

In this paper we investigate how pixel- and latent-based self-supervised objectives shape the representations learned from US images, and propose a \textbf{Dec}oded \textbf{\acs{JEPA}} pretraining framework, \textbf{DecJEPA}, that combines fine-grained spatial detail with global image understanding.
Furthermore, we introduce spectral-domain corruptions to the context views, challenging the model not only to predict target representations from the visible context, but also to disentangle underlying structural features from corruption. We hypothesize that by challenging the pretraining task, we encourage the learning of representations that are more robust to acquisition related artifacts, commonly encountered in ultrasound imaging. 
Overall our contributions are:

\begin{itemize}
    \item A novel US pretraining objective that combines a \acs{JEPA}-pretraining latent objective with a pixel-level reconstruction loss. 
    \item A spectral-masking data augmentation strategy in the JEPA paradigm that improves robustness to \acs{US} artifacts 
    \item An extensive evaluation on six downstream \acs{US} classification datasets under simulated ultrasound acquisition artifacts, demonstrating superior overall performance over the baselines.
\end{itemize}

\section{Related Work}
In the domain of US, several works have contributed foundation models that remain effective under label scarcity and distribution shifts. 
\paragraph{Pixel-based reconstruction in \acs{US}.}
\citet{rahman2024ultramae} are among the first to introduce the conventional \acs{MAE}~\citep{he2022masked} framework to \acs{US} images and videos. Subsequently, \citet{megahed2026usf} propose USF-MAE, where they apply \acs{MAE} pretraining of \acs{US} frames collected from open-source datasets and substantially increasing the pretraining corpus to approximately $370$k images.
Particularly relevant to our approach, \citet{kang2023deblurring} introduce a deblurring masked auto-encoder framework, where they increase the complexity of the reconstruction task by blurring the input images. Their model is trained to reconstruct the original images, from partially masked, blurred observations.
Along similar lines,~\citet{jiao2024usfm} build USFM, a foundation model pretrained on over three million multi-organ US images with a dual spatial-frequency masking strategy, where inputs are corrupted through spatial and frequency band masking, and the model is trained to reconstruct the original image.
More recently,~\citet{ma2026tinyusfm} propose TinyUSFM, 
a lightweight ViT-T encoder distilled from USFM, that adopts their spectral-spatial masked strategy~\citep{jiao2024usfm} within a MAE framework.

\paragraph{Latent-based methods in US.}
Beyond reconstruction-based objectives, prediction-based approaches have also been explored in ultrasound imaging. 
URFM~\citep{kang2025urfm} is a foundation model pretrained with a representation-based \acs{MIM} framework~\citep{xie2022simmim}. By aligning the encoder representations with those from a BiomedCLIP encoder~\citep{zhang2023biomedclip}, the framework aims to learn representations that are robust to organ imbalance and noise.~\citet{ambsdorf2025general} introduce UltraDINO, a foundation model pretrained exclusively on fetal ultrasound images using the DINO self-distillation framework~\citep{caron2021emerging}.
More recently, \citet{radhachandran2026usjepa} propose US-JEPA, the first application of the \acs{JEPA} approach to ultrasound imaging. Their approach leverages representations distilled from the URFM encoder as prediction targets, relying on a large-scale corpus of publicly available \acs{US} images. 

\paragraph{Combining latent predictions and pixel reconstructions.}
Combining latent and pixel-level objectives has been explored for natural images. \citet{park2023self} show that masked image modeling and contrastive learning learn complementary features and propose a joint objective. MR-MAE~\citep{gao2024mimic} regularizes the \acs{MAE} pixel loss by also predicting features from pretrained teacher encoders, while CAE~\citep{chen2024context} predicts latent representations of masked patches before decoding them. PiLaMIM~\citep{lee2025pilamim} combines pixel and latent masked image modeling to exploit their complementary strengths. In the \acf{EHR} domain, \citet{krahenmann2026learning} combine reconstruction-based and predictive-based objectives for SSL pretraining on intensive care time-series data.

Our method is the first to combine an SSL \acs{JEPA} objective with pixel-space reconstruction in the domain of US imaging, adding a spectral-masking augmentation, and without relying on an externally pretrained teacher or necessitating extensive data.

\section{Method}
In our framework, input images are first corrupted in the spectral domain with a probability $p$, as illustrated in Figure~\mbox{\ref{fig:freq_jepa_method}}.A. Context patches are then randomly sampled and introduced into the DecJEPA framework, which is illustrated in Panel B on the same figure. Finally, frozen encoder representations are passed to trainable attentive probes, that are optimized on multi-organ downstream malignancy detection tasks (see~Figure~\ref{fig:freq_jepa_method}.C). 
\begin{figure}[h!]
\floatconts
{fig:freq_jepa_method}
{\caption{Overview of our pretraining and fine-tuning framework. \textbf{A.} Context view generation. With probability $p$, the input image is masked in Fourier space $\mathcal{F}$ with a randomly sampled filter; target blocks are then masked out. \textbf{B.} The context encoder $E_{\theta}$ processes the context view, from its output $z_{ctx}$, the predictor $P_{\phi}$ regresses the target-block representations $h_{tgt}$ computed by the EMA target encoder $E_{\bar{\theta}}$ from the uncorrupted image $x$. The decoder block $D_{\psi}$ decodes a reconstructed $\hat{x}$ from the context representation $z_{ctx}$. \textbf{C.}~Downstream malignancy classification on five organ types.}}
    {\includegraphics[width=\linewidth]{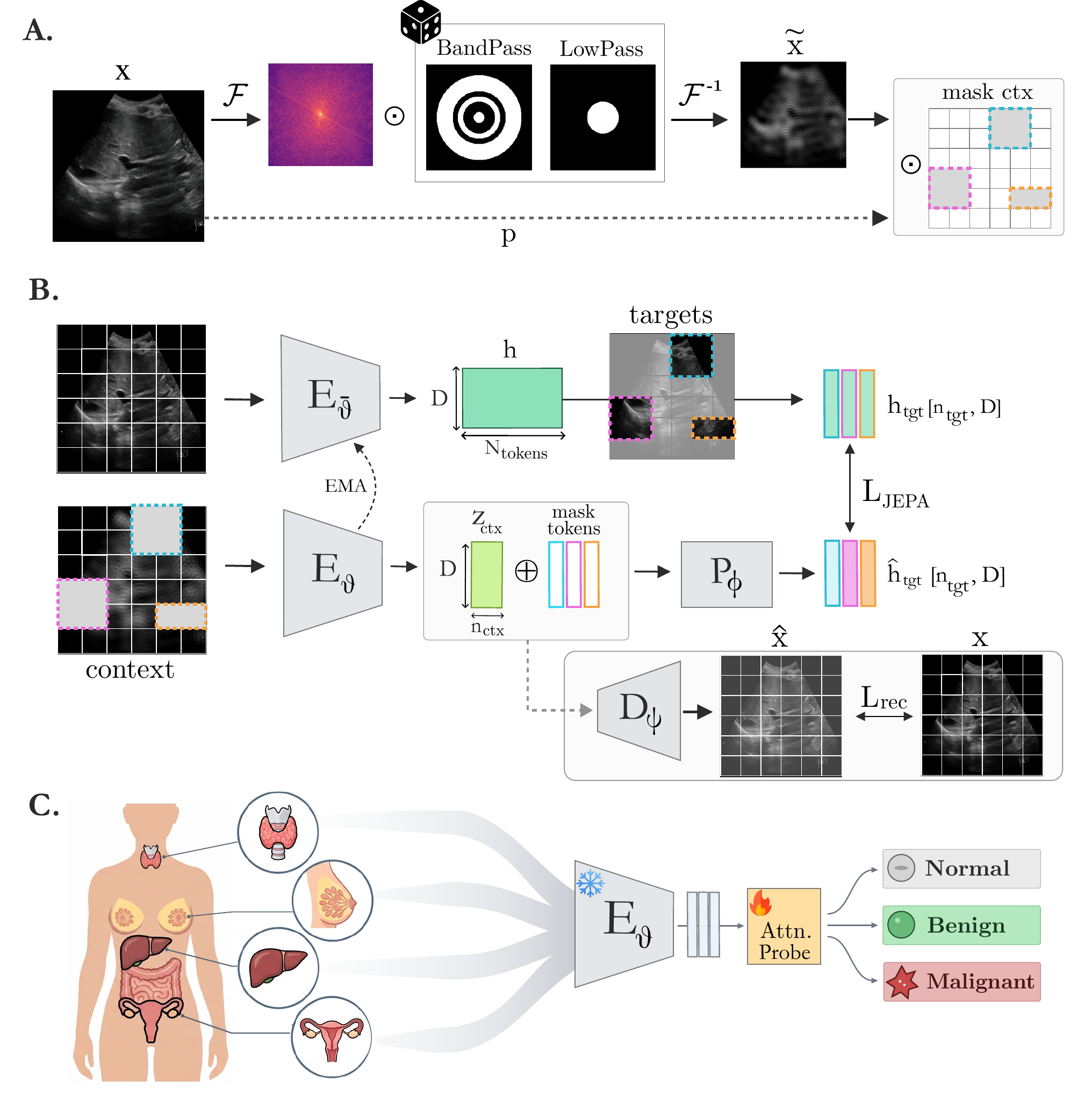}}
\end{figure}
\paragraph{Frequency corruption.}
To learn representations that are less sensitive to acquisition-dependent variations, we expose the encoder to diverse spectral perturbations during pretraining. While spectral masking has been used as a masked-modelling objective~\citep{xie2022masked, jiao2024usfm}, we are the first to employ it as a data augmentation strategy, combining randomly sampled low-pass and band-pass filters.

Given a batch of images $X=\{x_i\}_{i=1}^{N}$ with $x_i\in\mathbb{R}^{C\times H\times W}$, each sample is corrupted in the frequency domain with probability $p$. The corrupted sample is obtained as:
\begin{equation}
\tilde{x}_i=\mathcal{F}^{-1}\left(M\odot\mathcal{F}(x_i)\right),
\end{equation}
where $\mathcal{F}$ denotes the 2D discrete Fourier transform applied independently to each channel, and $M\in\{0,1\}^{H\times W}$ is either a low-pass mask $M_l$ or a band-pass mask $M_b$~\citep{jiao2024usfm}, sampled with equal probability (see Figure~\ref{fig:freq_jepa_method}.A). 

Let $d(u,v)$ denote the Euclidean distance of frequency $(u,v)$ from the center of the spectrum, each individual band-stop filter removes an annulus of outer radius $r_k$ and bandwidth $b_k$ (Eq.~\ref{eq:elementary_filters}):
\begin{equation}\label{eq:elementary_filters}
M_k(u,v)=
\begin{cases}
0, & r_k-b_k\leq d(u,v)\leq r_k,\\
1, & \text{otherwise},
\end{cases}
\end{equation}
where the bandwidth $b_k$ increases with the radius $r_k$ as $b_{k+1}=b_k+\min(\lfloor\gamma b_k\rfloor,\Delta_{\max})$, and $r_{k+1}=r_k+b_{k+1}$. Here, $\gamma$ and $\Delta_{\text{max}}$ are hyperparameters with values reported in Table~\ref{tab:pretrain-config} in the Appendix.
The band-pass mask $M_b$, combines a random subset $\mathcal{S}\subset\{1,\dots,K\}$ of $|\mathcal{S}|=B$ elementary filters. In contrast, the low-pass mask $M_l$ retains frequencies within a randomly sampled cutoff radius $r_l$, defined by $r_l\sim\mathcal{U}(r_{\min},r_{\max})$, and can be denoted with a combination of the elementary filters $M_k$ (Eq.~\ref{eq:filter_generation}). 
\begin{equation}\label{eq:filter_generation}
M_b=\prod_{k\in\mathcal{S}}M_k,\qquad M_l=\prod_{k:\,r_k>r_l}M_k.
\end{equation}

\paragraph{DecJEPA.}
The architecture of our framework comprises a student encoder $E_{\theta}$, a predictor $P_{\phi}$, a decoder $D_{\psi}$, and a teacher encoder $E_{\bar\theta}$, whose parameters are derived from an exponential moving average of the student encoder parameters: $\bar\theta\leftarrow m\bar\theta+(1-m)\theta$. 

Following I-\acs{JEPA} \citep{assran2023self}, a context block $\mathcal{C}$ and a set of target blocks $\mathcal{T}$ are sampled from the patch grid of each image. Context patches from corrupted samples $\tilde{x}_\mathcal{C}$, are introduced into the student encoder, which produces context representations $z_{ctx}$. The teacher encoder, in contrast, processes the original sample $x$, and its outputs at the target positions $\mathrm{sg}\big(E_{\bar\theta}(x)\big)_{\mathcal{T}}$ serve as regression targets, where $\mathrm{sg}(\cdot)$ denotes the stop-gradient operator.
The predictor $P_\phi$ is then used to recreate the target representations $h_{tgt}$ from the context representations of the student encoder $z_{ctx}$ (Eq.~\ref{eq:jepa_latent_notation}):
\begin{equation}\label{eq:jepa_latent_notation}
z_{\mathrm{ctx}}=E_\theta(\tilde{x}_{\mathcal{C}}),\qquad
\hat{h}_{\mathrm{tgt}}=P_\phi(z_{\mathrm{ctx}}),\qquad
h_{\mathrm{tgt}}=\mathrm{sg}\big(E_{\bar\theta}(x)\big)_{\mathcal{T}}.
\end{equation}
We decode the context representations $z_{ctx}$ with an additional module $D_\psi$, implemented as a two-layer transformer block that reconstructs the original image $\hat{x} = D_\psi(z_{ctx})$.
Our pretraining objective is denoted as:
\begin{equation}\label{eq:pretraining_objective}
\mathcal{L}=\mathcal{L}_{\mathrm{jepa}}+\lambda\mathcal{L}_{\mathrm{rec}},
\end{equation}
with the $\mathcal{L}_\text{JEPA}$ term calculated through a cosine similarity loss, $1-cos (\alpha)$, where $\alpha$ represents the angle or similarity between the predicted and target representation vectors (Eq.~\ref{eq:jepa_cosine}). 
\begin{equation}\label{eq:jepa_cosine}
\mathcal{L}_{\mathrm{jepa}}=\frac{1}{N|\mathcal{T}|}\sum_{i=1}^{N}\sum_{j\in\mathcal{T}}\left(1- \frac{\hat{h}_{ij}^{\top}h_{ij}}{\|\hat{h}_{ij}\|_2\,\|h_{ij}\|_2}\right).
\end{equation}

The pixel-based reconstruction $\lambda\mathcal{L}_\text{rec}$, is the mean squared error with respect to the uncorrupted image over all pixels, where $\lambda$ is a hyperparameter defined in Appendix~\ref{ap:pretraining}.
\begin{equation}
\mathcal{L}_{\mathrm{rec}}=\frac{1}{N C H W}\sum_{i=1}^{N}\|\hat{x}_i-x_i\|_2^2.
\end{equation}

\section{Experimental Setup}\label{sec:experimental}
\paragraph{Datasets.}
Our pretraining dataset consists of approximately 350k ultrasound images retrieved from the RadImagenet dataset \citep{mei2022radimagenet}, a publicly available dataset consisting of images of multiple modalities and pathologic conditions.
Downstream evaluation is performed on six external datasets spanning different organs: liver \citep{yiming2022annotated},  breast \citep{gomez2024bus,al2020dataset}, ovary \citep{zhao2022mmotu}, uterine \citep{cai2024lightweight} and thyroid \citep{zhang2025tn5000}. Table~\ref{tab:dataset_distribution} reports the specific number of images used for pretraining and downstream evaluation.

\begin{table}[ht]
\floatconts
  {tab:dataset_distribution}%
  {\caption{Pretraining corpus and downstream evaluation datasets.}}
\centering
\resizebox{\linewidth}{!}{%
\begin{tabular}{@{}ll lrr@{}}
\toprule
 & \textbf{Datasets} & \textbf{Organ region} & \textbf{\# Classes} & \textbf{\# Images} \\
\midrule
\multirow[c]{4}{*}{\parbox[c]{1.8cm}{\centering\textbf{Pretraining}}}
  & \multirow[c]{4}{*}{\parbox[c]{3cm}{\centering RadImageNet\\\citep{mei2022radimagenet}}}
  & Abdominal      &  9 & 252{,}059 \\
  &               & Pelvic         &  4 &  18{,}023 \\
  &               & Thyroid        &  2 &  87{,}358 \\
  &               & \textbf{Total} & \textbf{15} & \textbf{357{,}440} \\
\bottomrule
\\
\toprule
 &  & \textbf{Organ type} & \textbf{Task} & \textbf{\# Images}\\
\midrule
\multirow[c]{6}{*}{\parbox[c]{2.8cm}{\centering\textbf{Downstream}}}
  & BUSBRA \citep{gomez2024bus}        & Breast  & Malignancy classification & 1{,}875 \\
  & BUSI \citep{al2020dataset}          & Breast  & Malignancy classification &   780 \\
  & UF1990 \citep{cai2024lightweight}   & Uterine & Fibroid classification    & 1{,}990 \\
  & TN5K \citep{zhang2025tn5000}        & Thyroid & Nodule classification     & 5{,}000 \\
  & AUL \citep{yiming2022annotated}     & Liver   & Lesion classification     &   734 \\
  & MMOTU \citep{zhao2022mmotu}         & Ovary   & Tumor classification      & 1{,}202 \\
\bottomrule
\end{tabular}%
}
\end{table}

\paragraph{Pretraining and Finetuning protocols.}
Pretraining is done for 100 epochs with batchsize of $128$ samples (see Figure~\ref{fig:validation_convergence}). Frozen encoders are then evaluated on six downstream classification tasks through attentive probing, following the strategy proposed in~\citep{munim2026echojepa}. More specifically, representations are passed to a one-layer transformer~\citep{vaswani2017attention} with $6$ heads and an embedding dimension of $384$, that is trained for $30$ epochs. For each run, we retain the checkpoint with the lowest validation cross-entropy loss. Attentive probes are trained with five-fold cross validation, repeated over three random seeds, and the fold with the highest validation AUROC is then evaluated on held-out test sets. Reported test scores correspond to the mean AUROC across seeds $\pm$ the standard deviation over $5$ bootstrap resamples of $90\%$ of the samples. We rely on the original train-validation-test splits when available, and perform a patient-based splitting for the liver, breast (BUSBRA), and thyroid datasets.
Pretraining and finetuning are performed on one NVIDIA A100 40\,GB; further implementation details are given in Appendix~\ref{ap:pretraining} and~\ref{ap:downstream}. 

\paragraph{Stress Testing.}
Encoder representation robustness is tested against four types of simulated artifacts: depth attenuation, acoustic shadowing, blurring and speckle noise~\citep{radhachandran2026usjepa,munim2026echojepa}. 
More specifically, we evaluate the probed models on test splits corrupted with three levels of artifact intensity (i.e. low, medium, high). Details on the generation of these synthetic corruptions can be found in Appendix~\ref{app:synthetic_corruption}.

\paragraph{Baselines.}
We compare the performance of our proposed method against three frozen ultrasound state-of-the-art models: D-MAE (ViT-B)~\citep{kang2023deblurring}, USFM (ViT-B)~\citep{jiao2024usfm} and Tiny-USFM (ViT-T)~\citep{ma2026tinyusfm}.
We additionally report the performance of two baseline ViT-S encoders, pretrained from random initialization with vanilla MAE and \acs{JEPA} approaches ($\text{MAE}^*$ and $\text{JEPA}^*$). More specifically, our implementation of the JEPA baseline ($\text{JEPA}^*$) is based on an $L_1$ loss, following prior works that report improved training stability~\citep{assran2025v, radhachandran2026usjepa}.
\section{Results}
Figure~\ref{fig:mean_performance_under_corruption} summarizes the mean AUROC of all methods against the encoder size, on both the original, and the corrupted test sets.
\begin{figure}[h!]
\floatconts
{fig:mean_performance_under_corruption}
{\caption{Downstream classification performance vs encoder size. Mean AUROC (\%) as function of number of parameters of our method (in bold) and the baselines, on the original datasets (A), and corrupted test sets (B), averaged across datasets, corruption artifacts, and severities.}}
{\includegraphics[width=0.93\linewidth]{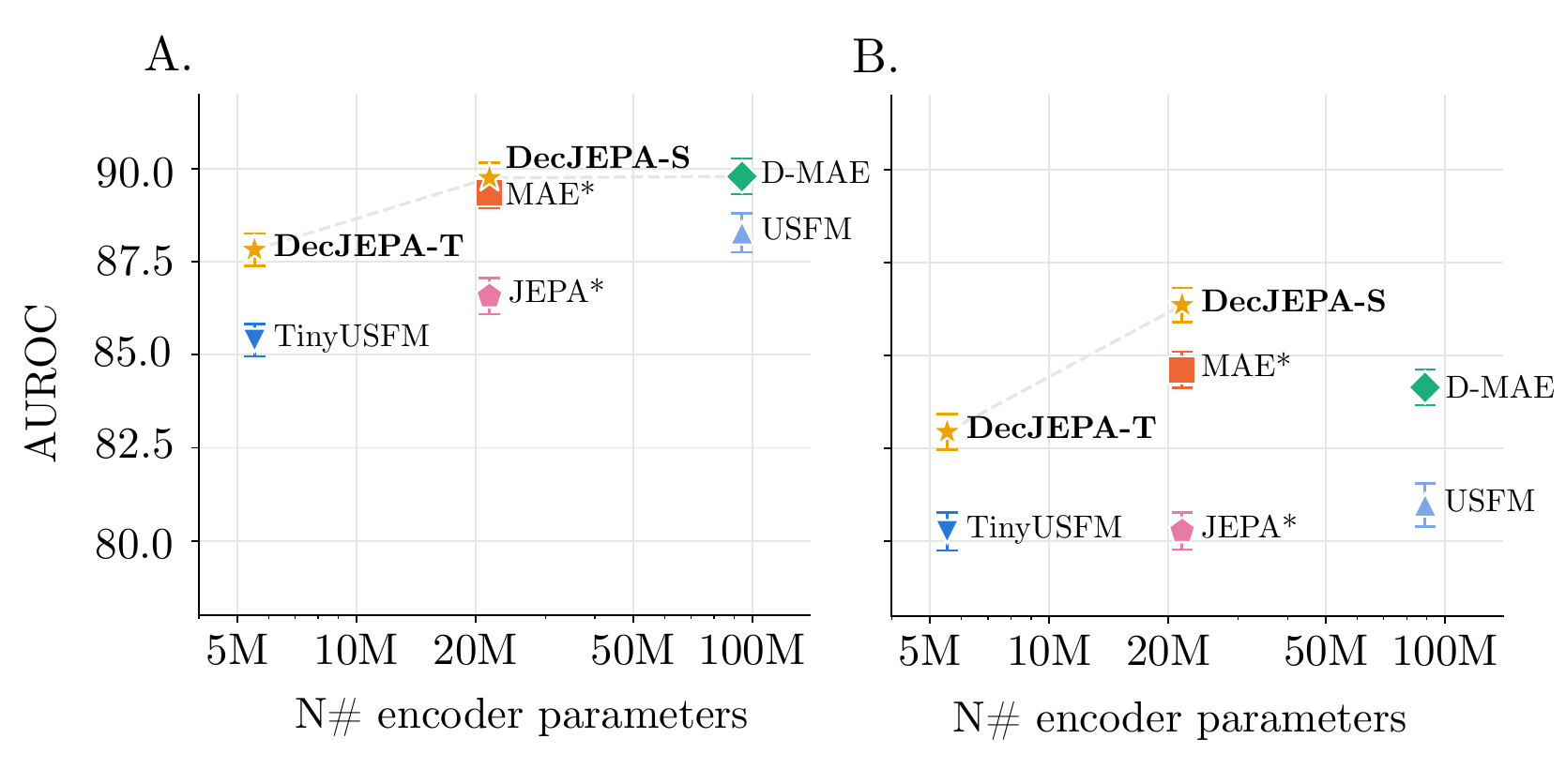}}

\end{figure}
\paragraph{DecJEPA matches the strongest baseline at a quarter of the size.}
Table~\ref{tab:final-highlight-clean-auc} reports attentive probing AUROC scores on the held-out test sets, as well as the weighted-mean AUROC value of each method. As observed on the table, our method outperforms vanilla \acs{JEPA} and TinyUSFM on almost all datasets, scoring marginally lower on the UF1990 dataset with respect to vanilla \acs{JEPA}. 
Our ViT-S encoder also outperforms the USFM model on five out of six datasets, with the largest gain observed on AUL; and it stays competitive with D-MAE, outperforming it on three datasets, and with vanilla MAE, which scores a higher AUROC value only on the UF1990 dataset.

Table~\ref{tab:final-ablation-clean-auc} in the Appendix reports AUROC classification scores from an ablation study of our method on the held-out test sets.
As shown in the table, the substantial performance gains over vanilla \acs{JEPA} ($\text{JEPA}-L_1$) can be attributed to both, the image decoder, and the spectral-masking data augmentation strategy. Switching the pretraining objective from the $L_1$ loss, to a cosine similarity loss, accounts for an overall improvement of $+1.6$ percentage points; adding the pixel decoder adds $+1.4$ percentage improvement on top of it. Finally, the combined effect with our spectral-masking augmentation, achieves the overall best performance. 

\begin{table}[ht!]
\caption{Classification AUROC scores on the original test sets (mean over three probing seeds $\pm$ bootstrap std). Highest per dataset in bold, second highest underlined. $^*$~Denotes pretraining from scratch.}
\centering
\label{tab:final-highlight-clean-auc}
\resizebox{\textwidth}{!}{
\begin{tabular}{lccrrrrrrr}
\toprule
 & \makecell{Model \\ Size} & \makecell{Pretraining \\ Data-Size} & AUL & BUSBRA & TN5000 & MMOTU & BUSI & UF1990 & \textbf{Overall} \\
\midrule
TinyUSFM & ViT-T & 200,000 & 82.8\,{\scriptsize$\pm$0.8} & 82.1\,{\scriptsize$\pm$0.7} & 86.0\,{\scriptsize$\pm$0.3} & 82.3\,{\scriptsize$\pm$0.4} & 87.6\,{\scriptsize$\pm$1.1} & 90.2\,{\scriptsize$\pm$0.3} & 85.4\,{\scriptsize$\pm$0.4} \\
USFM & ViT-B & 2,187,915 & 80.4\,{\scriptsize$\pm$1.0} & 83.4\,{\scriptsize$\pm$0.8} & \underline{90.9}\,{\scriptsize$\pm$0.4} & 83.9\,{\scriptsize$\pm$0.4} & 91.3\,{\scriptsize$\pm$1.0} & 92.5\,{\scriptsize$\pm$0.4} & 88.3\,{\scriptsize$\pm$0.5} \\
D-MAE & ViT-B & 290,675 & 84.1\,{\scriptsize$\pm$0.7} & \underline{84.7}\,{\scriptsize$\pm$0.7} & \textbf{92.1}\,{\scriptsize$\pm$0.4} & 85.0\,{\scriptsize$\pm$0.4} & \textbf{94.6}\,{\scriptsize$\pm$0.6} & \underline{93.6}\,{\scriptsize$\pm$0.3} & \textbf{89.8}\,{\scriptsize$\pm$0.5} \\
$\text{MAE}^*$ & ViT-S & 357,440 & 87.0\,{\scriptsize$\pm$0.8} & 84.3\,{\scriptsize$\pm$0.7} & 90.1\,{\scriptsize$\pm$0.4} & \underline{86.4}\,{\scriptsize$\pm$0.2} & 91.6\,{\scriptsize$\pm$0.5} & \textbf{95.2}\,{\scriptsize$\pm$0.4} & \underline{89.4}\,{\scriptsize$\pm$0.4} \\
$\text{JEPA}^*$ & ViT-S & 357,440 & \underline{87.5}\,{\scriptsize$\pm$0.5} & 79.7\,{\scriptsize$\pm$0.7} & 86.4\,{\scriptsize$\pm$0.5} & 84.7\,{\scriptsize$\pm$0.5} & 92.0\,{\scriptsize$\pm$0.5} & 93.1\,{\scriptsize$\pm$0.3} & 86.6\,{\scriptsize$\pm$0.5} \\
\midrule
\textbf{DecJEPA} & ViT-T & 357,440 & 85.1\,{\scriptsize$\pm$0.4} & 82.5\,{\scriptsize$\pm$0.6} & 89.4\,{\scriptsize$\pm$0.3} & 85.4\,{\scriptsize$\pm$0.4} & 90.7\,{\scriptsize$\pm$0.8} & 91.1\,{\scriptsize$\pm$0.4} & 87.8\,{\scriptsize$\pm$0.4} \\
\textbf{DecJEPA} & ViT-S & 357,440 & \textbf{87.8}\,{\scriptsize$\pm$0.8} & \textbf{85.0}\,{\scriptsize$\pm$0.7} & 90.5\,{\scriptsize$\pm$0.4} & \textbf{88.6}\,{\scriptsize$\pm$0.2} & \underline{93.2}\,{\scriptsize$\pm$0.6} & 92.9\,{\scriptsize$\pm$0.3} & \textbf{89.8}\,{\scriptsize$\pm$0.4} \\
\bottomrule
\end{tabular}
}
\end{table}

\paragraph{DecJEPA best preserves discriminative information under simulated artifacts.}
Figure~\ref{fig:corrupted_test_spiderplots} reports the performance of the models on test sets corrupted with our synthetic artifacts at low, medium and high severity, averaged across datasets (values in Table~\ref{tab:final-highlight-by-severity-means-auc}, per-dataset results in Tables~\ref{tab:final-highlight-by-severity-med-auc}, ~\ref{tab:final-highlight-by-severity-low-auc}, and~\ref{tab:final-highlight-by-severity-high-auc}). 

Under depth attenuation and blurring, our method achieves AUROC gains of up to $4.2$ and $3.8$ percentage points, respectively, compared with the strongest baseline. On shadowing, the improvement decays to up to 0.5 percentage points, and on speckle noise, DecJEPA (ViT-S) remains the second strongest method after D-MAE (ViT-B). 

\begin{figure}[h!]
    \floatconts
    {fig:corrupted_test_spiderplots}
    {\caption{Mean AUROC (\%) across the six downstream datasets of DecJEPA-S (bold) and the ViT-S and ViT-B baselines on the original test sets (O), and test sets corrupted with low, medium and high severity of speckle noise (S), blur (B), depth attenuation (D.A.), and acoustic shadowing (A.S).}}{\includegraphics[width=\linewidth]{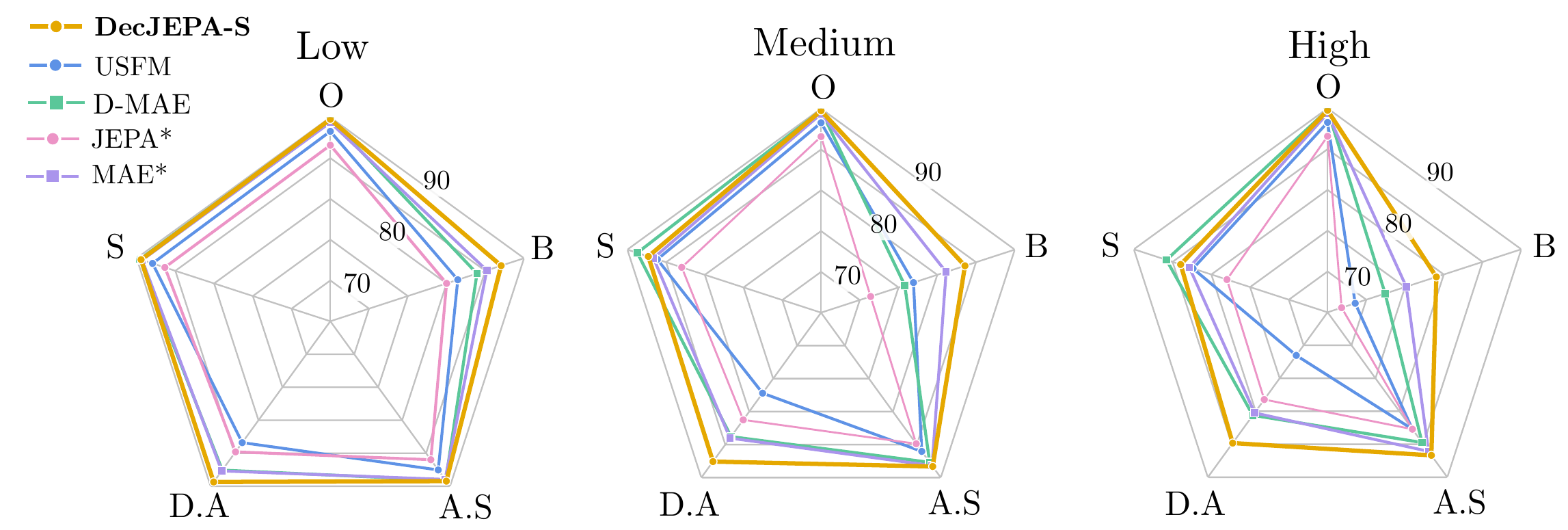}}
\end{figure}

Table~\ref{tab:final-ablation-high-severity-mean-auc} reports an ablation of our pretraining objective on the six datasets corrupted at high severity; results on corrupted samples with low and medium severities are detailed in Table~\ref{tab:final-ablation-by-severity-means-auc}.
Over the JEPA baseline (JEPA-L1), the pixel-based objective ($+$Decoder) gives gains of up to $6$ percentage points, whereas spectral masking ($+$Freq. Corruption) shows substantial gains under blur, with an improvement of $7.2$ percentage points.

\begin{table}[ht]
\floatconts
{tab:final-ablation-high-severity-mean-auc}
{\caption{Ablation of our proposed method: mean AUROC scores on test samples corrupted with high severity (mean over seeds $\pm$ bootstrap std). Overall = average scores over every dataset and corruption, weighted by the test-set size. SM: Spectral Masking, LL: Latent loss, PL: Pixel loss. Highest per dataset in bold, second highest underlined.}}
{\resizebox{\textwidth}{!}{
\begin{tabular}{lccccccc|c}
\midrule
 & \multicolumn{3}{c}{Pretraining} & \multicolumn{5}{c}{AUROC (\%)} \\
\cmidrule(lr){2-4} \cmidrule(lr){5-9}
 & SM & LL & PL & Attenuation & Blur & Shadowing & Speckle & Overall \\
\midrule
MAE & \xmark & \xmark & \cmark & 80.2\,$\pm$0.7 & \underline{75.2}\,$\pm$0.5 & \underline{86.1}\,$\pm$0.5 & 82.8\,$\pm$0.5 & \underline{81.1}\,$\pm$0.6 \\
\acs{JEPA}-L1 ($\text{JEPA}^*$) & \xmark & \cmark & \xmark & 78.2\,$\pm$0.5 & 66.8\,$\pm$0.6 & 82.7\,$\pm$0.4 & 78.0\,$\pm$0.5 & 76.4\,$\pm$0.5 \\
\acs{JEPA}-Cosine Sim. & \xmark & \cmark & \xmark & 78.4\,$\pm$0.6 & 65.9\,$\pm$0.5 & 85.1\,$\pm$0.4 & 78.8\,$\pm$0.6 & 77.0\,$\pm$0.5 \\
+Freq. Corruption & \cmark & \cmark & \xmark & 79.2\,$\pm$0.5 & 74.0\,$\pm$0.8 & 84.7\,$\pm$0.4 & 79.5\,$\pm$0.6 & 79.4\,$\pm$0.6 \\
+Decoder & \xmark & \cmark & \cmark & \underline{82.5}\,$\pm$0.5 & 72.8\,$\pm$0.6 & 85.5\,$\pm$0.4 & \underline{83.3}\,$\pm$0.5 & \underline{81.1}\,$\pm$0.5 \\
\textbf{DecJEPA} & \cmark & \cmark & \cmark & \textbf{84.8\,$\pm$0.4} & \textbf{79.0\,$\pm$0.5} & \textbf{86.7\,$\pm$0.4} & \textbf{84.0\,$\pm$0.6} & \textbf{83.6\,$\pm$0.5} \\
\midrule
\end{tabular}%
}}
\end{table}

\section{Discussion and Conclusion}
In this paper, we introduce a novel pretraining paradigm for ultrasound imaging that combines a latent-prediction-based loss with a pixel-level reconstruction objective, enhancing the representation learning of fine-grained visual details, and outperforming all baselines under commonly observed ultrasound artifacts. 

Our results show that on classification test sets, most of the improvements over the JEPA baseline can be attributed to the pixel-based reconstruction objective, which encourages the encoder to preserve fine-grained spatial information, and improves its performance across all the evaluated datasets.
The proposed spectral-masking augmentation, in contrast, shows the greatest gains under simulated ultrasound artifacts.
More specifically, on samples corrupted with blur artifacts, our method achieves the largest performance improvements. We attribute this behavior to the encoder's exposure to spectral perturbations that share characteristics with those induced by blurring. 
Similar benefits are observed on samples corrupted with depth attenuation, where discriminative visual information becomes progressively obscured. We hypothesize that our approach encourages the learning of representations that are less influenced by the absence of spectral information, which may facilitate the disentanglement of structure from obscured spatial details.  
The gains under speckle and shadowing are, however, less significant. There, all methods decay less severely and consequently, the improvement is smaller. 

We acknowledge several limitations of our work. First, our experiments are limited to small architectures (ViT-S and ViT-T), leaving the scalability and effectiveness of our approach on larger architectures to be investigated in future work. Second, our evaluation focuses exclusively on a downstream classification task; although tumor characterization relies on fine-grained spatial features, future work will explore the benefits of our approach on tasks that explicitly require spatial precision, such as anatomical segmentation and tumor delineation. Third, our robustness evaluation relies on simulated ultrasound artifacts. Future work will also evaluate the benefits of spectral masking on images corrupted with real acquisition artifacts.

Overall, our findings underscore that, in ultrasound image classification, where fine-grained visual details provide important cues for malignancy screening, pretraining objectives should encourage the capturing of pixel-level information, while maintaining robustness to the noise and artifacts inherent to this imaging modality.

\clearpage

\section{Acknowledgments}
MC and PF are supported by the Basel Research Center for Child Health (BRCCH). This work was also supported by SciCORE.

\bibliography{midl-samplebibliography}

\clearpage

\appendix
\setcounter{figure}{0}
\setcounter{table}{0}
\renewcommand{\thefigure}{S.\arabic{figure}}
\renewcommand{\thetable}{S.\arabic{table}}
\renewcommand{\theHfigure}{S.\arabic{figure}}
\renewcommand{\theHtable}{S.\arabic{table}}

\section{Pretraining}\label{ap:pretraining}

\begin{table}[ht]
\centering
\caption{Pretraining configuration of DecJEPA.}
\label{tab:pretrain-config}
\small
\begin{tabular}{ll}
\toprule
\textbf{Setting} & \textbf{Value} \\
\midrule
\multicolumn{2}{l}{\textit{Data}} \\
Input resolution & $224 \times 224$ \\
Normalisation & ImageNet mean / std \\
Augmentation & Random resized crop: scale $[0.6, 1.0]$ \\ & HFlip \\
\quad Random Erase: &$p=0.5$, Area: $(0.01,0.08)$ \\
\midrule
\multicolumn{2}{l}{\textit{Architecture}} \\
Positional embedding & fixed 2D sin-cos, no [CLS] \\
ViT-S/16 \\
\quad Context / target encoder / predictor & 12 layers, 6 heads, dim 384 \\
\quad Pixel decoder & 2 layers, dim 384, 4 heads \\
ViT-T/16 \\
\quad Context / target encoder / predictor & 12 layers, 3 heads, dim 192 \\
\quad Pixel decoder & 2 layers, dim 192, 4 heads \\
\midrule
\multicolumn{2}{l}{\textit{Masking} (\acs{JEPA})} \\
Context masks (block, scale) & 1, $[0.85, 1.0]$ \\
Target masks (block, scale) & 4, $[0.15, 0.2]$ \\
Aspect ratio & $[0.75, 1.5]$ \\

\midrule
\multicolumn{2}{l}{\textit{Frequency corruption (context view only)}} \\
Masking Probability per image & $p=0.5$ \\
Spectral Filters: \\
\quad Low-pass & Circular cutoff $r \sim \mathcal{U}[0.15, 0.4]$ \\
\quad Band-stop (USFM \citep{jiao2024usfm}) & Concentric annuli removed in random order \\
\qquad Center kept & $r=3$\,px \\
\qquad First annulus & outer radius 4\,px \\
\qquad Annulus growth & $\gamma=1.5$, $\Delta_{\text{max}}=16$\,px \\
\midrule
\multicolumn{2}{l}{\textit{Optimisation}} \\
Optimiser & AdamW \citep{loshchilov2017decoupled} \\& $\beta = (0.9, 0.999)$ \\
EMA momentum (m) & $0.99925 \to 1.0$ \\
Epochs & 100 (2{,}792 iter/epoch) \\
Batch size & 128 \\
LR Schedule &  Cosine decay w/ Linear Warmup \\
\quad Linear warm-up (10 epx) & $5 \times 10^{-5} \rightarrow 2.5 \times 10^{-4}$ \\
\quad Cosine Decay & $2.5 \times 10^{-4} \to 2.5 \times 10^{-7}$ \\
Weight decay & $0.04 \rightarrow 0.4$ \\
\midrule
\multicolumn{2}{l}{\textit{Objective}} \\
Loss & $\lambda =1$ \\
\bottomrule
\end{tabular}
\end{table}

\begin{figure}[h!]
    \centering
    \includegraphics[width=0.9\linewidth]{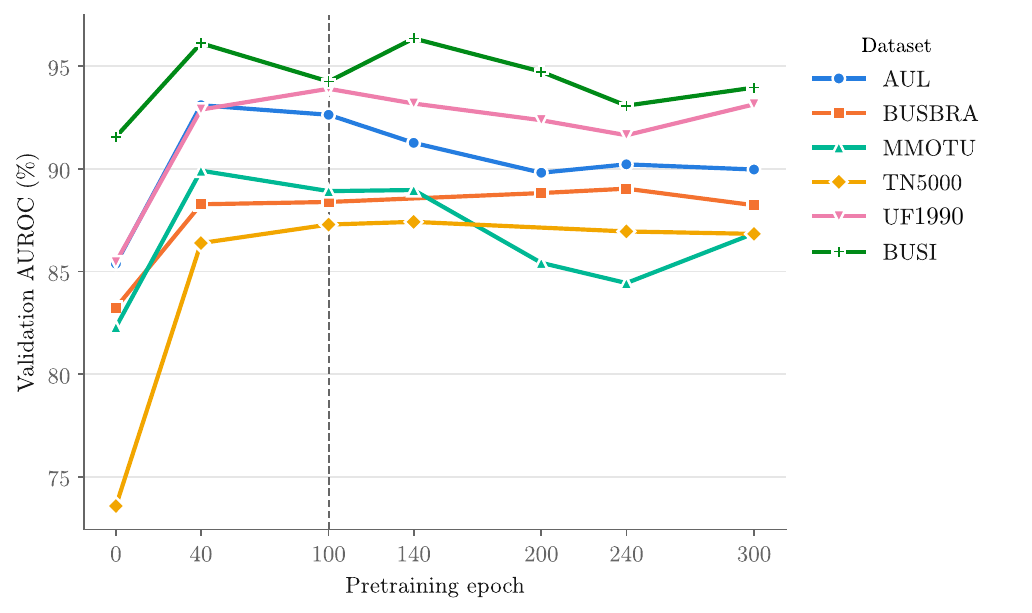}
    \caption{Validation AUROC scores of DecJEPA on the external datasets.}
    \label{fig:validation_convergence}
\end{figure}

\begin{table}[ht]
\centering
\caption{Pretraining of the MAE (ViT-S/16) baseline.}
\label{tab:mae-vits-pretraining}
\small
\begin{tabular}{ll}
\toprule
\multicolumn{2}{l}{\textit{Data}} \\
Input Resolution & $224 \times 224$ \\
Normalisation & ImageNet mean / std \\
\midrule
\multicolumn{2}{l}{\textit{Encoder}} \\
Architecture & ViT-S/16: 12 blocks, width 384, 6 heads, MLP ratio 4 \\
Positional embedding & fixed 2D sin-cos, [CLS] token \\
Parameters & 21.7\,M \\
Initialisation & random \\
\midrule
\multicolumn{2}{l}{\textit{Decoder}} \\
Architecture & 2 blocks, width 384, 4 heads \\
Parameters (encoder + decoder) & 25.6\,M \\
\midrule
\multicolumn{2}{l}{\textit{Objective}} \\
Masking & random patch masking, ratio 0.75 (49 of 196 patches visible) \\
Loss & MSE on the masked patches, normalised pixels (no per-patch norm.) \\
\midrule
\multicolumn{2}{l}{\textit{Optimisation}} \\
Optimiser & AdamW \citep{loshchilov2017decoupled} \\& $\beta = (0.9, 0.999)$ \\
Epochs & 100 (2{,}792 iter/epoch) \\
Batch size & 128 \\
LR Schedule &  Cosine decay w/ Linear Warmup \\
\quad Linear warm-up (10 epx) & $5 \times 10^{-5} \rightarrow 2.5 \times 10^{-4}$ \\
\quad Cosine Decay & $2.5 \times 10^{-4} \to 2.5 \times 10^{-7}$ \\
Weight decay & $0.04 \rightarrow 0.4$ \\
\bottomrule
\end{tabular}
\end{table}

\clearpage
\section{Downstream Evaluation}\label{ap:downstream}
\begin{table}[ht]
\centering
\caption{Downstream evaluation: attentive-probe hyperparameters, shared by every pre-trained encoder.}
\label{tab:downstream-probe-config}
\small
\begin{tabular}{ll}
\toprule
\textbf{Setting} & \textbf{Value} \\
\midrule
\multicolumn{2}{l}{\textit{Probe}} \\
Encoder & Frozen (all pre-trained weights) \\
Head & Attentive probe: 1 cross-attention block, 6 heads, width 384 \\
Input tokens & Patch tokens (no CLS) \\
Classifier & Linear layer, cross-entropy loss \\
\midrule
\multicolumn{2}{l}{\textit{Training}} \\
Epochs & 30 \\
Batch size & 32 \\
Optimiser & AdamW, $\beta = (0.9, 0.999)$ \\
Learning rate & $10^{-3}$, 1 warm-up epoch, cosine decay to $2.5 \times 10^{-7}$ \\
Gradient clipping & 5.0 \\
Train augmentation & Random cropping $[0.75, 1.0]$, H flip \\
Eval preprocessing & Resize 256, centre crop 224 \\
Resolution & $224 \times 224$ \\
\midrule
\multicolumn{2}{l}{\textit{Model selection}} \\
Cross-validation & 5 folds (train / val) \\
Stopping criterion & Epoch with the lowest validation loss \\
Best fold selection criterion & Highest validation AUROC \\
\bottomrule
\end{tabular}
\end{table}

\section{Synthetic Artifact Generators}\label{app:synthetic_corruption}
\subsection{Depth Attenuation}
As ultrasound waves penetrate the tissue there is a loss of acoustic energy associated to the internal friction and viscoelastic mechanical properties of the traversed tissue, that convert acoustic energy into heat. Consequently, the signal gets attenuated with increasing propagation distance.

One can model the attenuation of ultrasound signal with a simplification that only takes the vertical distance into consideration $(j)$ and attenuates the signal as:
\begin{equation}
    I_{att}(\text{i,j}) = I(\text{i,j}) \, \mathcal{T}_A(\text{i,j})
\end{equation}

where $\mathcal{T}_A \in [0,1]^{H \times W}$ represents the multiplicative attenuation map  that can be denoted as:
\begin{equation}
    \mathcal{T(\text{i,j})_A} = \text{max} \left(\tau_{min}, 1- \left(\frac{j}{H}\right)^{1/\lambda_a}\right).
\end{equation}

Similarly, $\tau_{min}$ corresponds to the minimum attenuation multiplier at the maximum depth, and $\lambda$ denotes the strength of the attenuation field. 

We implement this corruption with the \texttt{usaugment.albumentations} library that includes a \texttt{DepthAttenuation} function.
In our experiments, depth attenuation effects are injected at three different severity levels:
\begin{table}[ht]
\centering
\caption{Depth attenuation corruption parameters for different severity levels.}
\vspace{12pt}
\label{tab:depth_attenuation}
\begin{tabular}{lcc}
\textbf{Attenuation Severity} & \textbf{$\lambda_a$} & \textbf{$\tau_{min}$} \\
\midrule
Low  & 0.75 & 0.0 \\
Medium & 1.50 & 0.0 \\
High & 2.15 & 0.0 \\
\bottomrule
\end{tabular}
\end{table}

\subsection{Acoustic Shadowing}
Acoustic shadowing occurs when certain structures (e.g. bone, calcification) produce a strong reflection and/or attenuation of the ultrasound beam. The tissue located immediately behind the strong reflective object receives less acoustic energy, and appears darker from the resulting weaker echoes. 
Mathematically, we model this phenomenon as:
\begin{equation}
    I_{shadow}(\text{i,j}) = I(\text{i,j}) \, \mathcal{T}_S(\text{i,j})
\end{equation}
where $\mathcal{T}_S(\text{i,j})$ corresponds to the acoustic shadowing transform that one can model with a spatially controlled gaussian field: 
\begin{equation}
    \mathcal{T}_S(i,j) = 1 - \lambda_s \cdot \exp{ \left(-\frac{(i-\mu_i)^2}{2\sigma_i^2} - \frac{(j - \mu_j)^2}{2 \sigma_j^2} \right)} 
\end{equation}

where $s \in [0,1]$ denotes the strength of the shadowing effect, $(\mu_i, \mu_j)$ represent the localized intensity reduction at pixel location $(i,j)$, and $(\sigma_i, \sigma_j)$ denote the standard deviation of the gaussian in that location. 

We implement this artifact with the \texttt{GaussianShadowing} function available in the \texttt{usaugment.albumentations} library.
More specifically, we simulate this corruption artifact at three severity levels:  

\begin{table}[ht]
\centering
\caption{Gaussian shadow corruption parameters for different severity levels.}
\vspace{12pt}
\label{tab:gaussian_shadow}
\begin{tabular}{lccc}
\textbf{Shadowing Severity} & \textbf{$\lambda_{s}$} & \textbf{$\sigma_i$} & \textbf{$\sigma_j$} \\
\midrule
Low    & 0.4 & 0.15 & 0.15 \\
Medium & 0.6 & 0.20 & 0.20 \\
High   & 0.8 & 0.25 & 0.25 \\
\bottomrule
\end{tabular}
\end{table}

\subsection{Speckle Noise}
Speckle noise is an intrinsic characteristic of ultrasound imaging that arises from the coherent scattering of acoustic waves by microscopic structures (e.g., cells and fibres) within tissue. The returning echoes from these scatterers interfere constructively and destructively, producing the characteristic granular pattern observed in ultrasound images.

Speckle can be modelled as a multiplicative noise field $(\mathcal{T}_N(i,j))$, applied to the original image:

\begin{equation}
I_{\mathrm{speckle}}(i,j) = I(i,j)\cdot \mathcal{T}_N(i,j).
\end{equation}
The multiplicative noise field is defined as:

\begin{equation}
\mathcal{T}_N(i,j) =
\max\left(
0,
1+\lambda_n
\frac{(\mathbf{G}_k * N_0)(i,j)}
{\operatorname{std}(\mathbf{G}_k * N_0)+\epsilon}
\right),
\end{equation}

where $N_0(i,j)\sim\mathcal{N}(0,1)$ is an independently sampled Gaussian noise field, $(\mathbf{G}_k)$ denotes a Gaussian smoothing kernel with standard deviation (k), and (*) represents convolution. The resulting noise field is normalized to unit standard deviation before being scaled by $(\lambda)$, which controls the noise strength. The smoothing scale is defined as $(k=gW)$, where (g) is the grain parameter and (W) is the image width. This smoothing introduces spatial correlations into the noise field, controlling the size of the resulting speckle patterns.

We evaluate three noise severity levels, varying both the noise strength and grain size, as reported in Table~\ref{tab:speckle}.

\begin{table}[ht]
\centering
\caption{Speckle noise corruption parameters for different severity levels.}
\vspace{12pt}
\label{tab:speckle}
\begin{tabular}{lcc}
\textbf{Noise Severity} & \textbf{$\lambda_n$} & \textbf{Grain} \\
\midrule
Low    & 0.05 & 0.001 \\
Medium & 0.10 & 0.004 \\
High   & 0.15 & 0.004 \\
\bottomrule
\end{tabular}
\end{table}

\subsection{Blur}
Blurring in ultrasound occurs when the imaging system cannot accurately resolve spatial variations in the reflected acoustic signal. More specifically, this phenomenon occurs  when the size of a structure is smaller than the spatial resolution of the probe, resulting in a loss of fine spatial details.

We model the blurring effect by convolving the image with a gaussian kernel $\mathcal{T}_b$:
\begin{equation}
    I_{blur}(i,j) = (\mathcal{T}_b * I)(i,j)
\end{equation}

where $\mathcal{T}_b$ denotes a two dimensional isotropic Gaussian kernel expressed as:

\begin{align}
\mathcal{T}_b(u,v) &=
\frac{1}{2\pi \sigma_b^2}
\exp\left(
-\frac{u^2+v^2}{2\sigma_b^2}
\right), & u,v \in \{-4\sigma_b, 4\sigma_b\}
\end{align}

and $\sigma_b=\sigma W$.
We inject blurring at three intensity levels:
\begin{table}[ht]
\centering
\caption{Gaussian blurring corruption parameters.}
\vspace{12pt}
\label{tab:blur_parameters}
\begin{tabular}{lc}
\toprule
\textbf{Severity} & \textbf{$\sigma$} \\
\midrule
Low  & 0.004 \\
Medium & 0.008 \\
High & 0.015 \\
\bottomrule
\end{tabular}
\end{table}
\begin{figure}[h!]
    \centering
    \includegraphics[width=\linewidth]{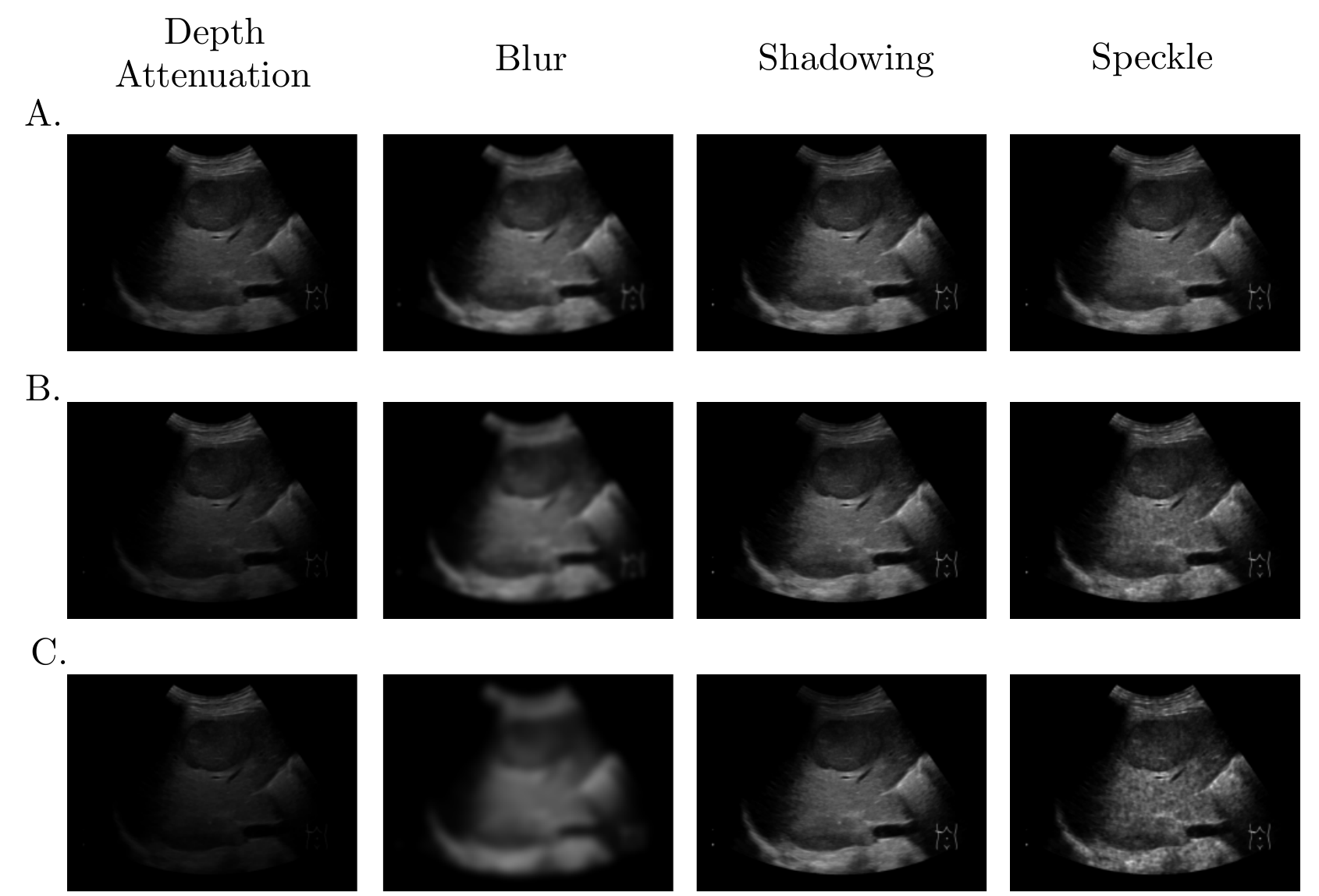}
    \caption{Examples of the effect of our corruption artifacts simulated on one sample from the AUL test dataset, with low (A), medium (B) and high severity (C).}
    \label{fig:stress_testing_example}
\end{figure}

\clearpage
\section{Extended Results}
Our proposed method combines latent-based prediction with a pixel-based reconstruction objective (Equation~\ref{eq:pretraining_objective}). We also explore the effect of computing the loss in the Fourier domain, that we refer to in Tables~\ref{tab:final-ablation-clean-auc} and~\ref{tab:final-ablation-by-severity-means-auc} as ``$\text{SM+FL}$'' and we expressed in Eq.~\ref{eq:frequency_based_loss} as:
\begin{equation}\label{eq:frequency_based_loss}
    \mathcal{L}_{rec}=\frac{1}{NCHW}\sum_{i=1}^N\|\mathcal{F}(\hat{x}_i) - \mathcal{F}(x_i)\|_2^2
\end{equation}

Similarly, we explore the effect of combining the pixel-based loss (PL) and the frequency-based loss (FL), where the reconstruction loss can be denoted as:
\begin{equation}
    \mathcal{L}_{rec}=\frac{1}{NCHW}\sum_{i=1}^N\|\mathcal{F}(\hat{x_i}) - \mathcal{F}(x_i)\|_2^2 + \|\hat{x_i}-x_i\|_2^2
\end{equation}
On the ablation Tables~\ref{tab:final-ablation-clean-auc} and~\ref{tab:final-ablation-by-severity-means-auc}, we refer to this last variant as ``SM+FL+PL''.

\begin{table}[ht]
\centering
\caption{Ablation of the pretraining objective. Classification AUROC (\%) scores on the clean test sets (mean over seeds $\pm$ bootstrap std over test-set resamples).
SM: spectral-masking data augmentation; LL: Latent loss; PL: Pixel Loss; FL: Frequency loss. Highest per row in bold, second highest underlined.}
\label{tab:final-ablation-clean-auc}
\resizebox{\textwidth}{!}{%
\begin{tabular}{lccccccccccc}
\toprule
 & \multicolumn{4}{c}{Pretraining} & \multicolumn{7}{c}{AUROC} \\
\cmidrule(lr){2-5} \cmidrule(lr){6-12}
Model & SM & LL & PL & FL & AUL & BUSBRA & TN5000 & MMOTU & BUSI & UF1990 & Overall \\
\midrule
MAE & \xmark & \xmark & \cmark & \xmark & 87.0\,{\scriptsize$\pm$0.8} & 84.3\,{\scriptsize$\pm$0.7} & 90.1\,{\scriptsize$\pm$0.4} & 86.4\,{\scriptsize$\pm$0.2} & 91.6\,{\scriptsize$\pm$0.5} & \textbf{95.2}\,{\scriptsize$\pm$0.4} & 89.4\,{\scriptsize$\pm$0.4} \\
JEPA-L1 ($\text{JEPA}^*$) & \xmark & \cmark & \xmark & \xmark & 87.5\,{\scriptsize$\pm$0.5} & 79.7\,{\scriptsize$\pm$0.7} & 86.4\,{\scriptsize$\pm$0.5} & 84.7\,{\scriptsize$\pm$0.5} & 92.0\,{\scriptsize$\pm$0.5} & 93.1\,{\scriptsize$\pm$0.3} & 86.6\,{\scriptsize$\pm$0.5} \\
JEPA-Cosine Sim. & \xmark & \cmark & \xmark & \xmark & 87.5\,{\scriptsize$\pm$0.5} & 82.2\,{\scriptsize$\pm$0.7} & 88.6\,{\scriptsize$\pm$0.4} & 85.8\,{\scriptsize$\pm$0.6} & 92.8\,{\scriptsize$\pm$0.8} & 93.8\,{\scriptsize$\pm$0.2} & 88.2\,{\scriptsize$\pm$0.5} \\
+Freq.Corruption & \cmark & \cmark & \xmark & \xmark & \textbf{88.7}\,{\scriptsize$\pm$0.7} & 82.0\,{\scriptsize$\pm$0.7} & 88.3\,{\scriptsize$\pm$0.3} & 85.6\,{\scriptsize$\pm$0.5} & 91.5\,{\scriptsize$\pm$0.6} & \underline{94.2}\,{\scriptsize$\pm$0.3} & 88.1\,{\scriptsize$\pm$0.4} \\
+Decoder & \xmark & \cmark & \cmark & \xmark & 85.5\,{\scriptsize$\pm$0.8} & \textbf{86.5}\,{\scriptsize$\pm$0.5} & 90.0\,{\scriptsize$\pm$0.5} & \textbf{88.7}\,{\scriptsize$\pm$0.3} & \textbf{95.1}\,{\scriptsize$\pm$0.5} & 92.0\,{\scriptsize$\pm$0.4} & \underline{89.6}\,{\scriptsize$\pm$0.5} \\
\hdashline
SM + FL & \cmark & \cmark & \xmark & \cmark & 85.9\,{\scriptsize$\pm$0.8} & 80.9\,{\scriptsize$\pm$0.7} & 90.1\,{\scriptsize$\pm$0.4} & 86.8\,{\scriptsize$\pm$0.6} & 93.7\,{\scriptsize$\pm$0.7} & 87.9\,{\scriptsize$\pm$0.5} & 87.8\,{\scriptsize$\pm$0.5} \\
SM + FL + PL & \cmark & \cmark & \cmark & \cmark & \underline{87.9}\,{\scriptsize$\pm$0.6} & 84.8\,{\scriptsize$\pm$0.6} & \textbf{90.6}\,{\scriptsize$\pm$0.4} & 86.5\,{\scriptsize$\pm$0.4} & \underline{94.8}\,{\scriptsize$\pm$0.4} & 93.5\,{\scriptsize$\pm$0.4} & \underline{89.6}\,{\scriptsize$\pm$0.4} \\
\textbf{DecJEPA} & \cmark & \cmark & \cmark & \xmark & 87.8\,{\scriptsize$\pm$0.8} & \underline{85.0}\,{\scriptsize$\pm$0.7} & \underline{90.5}\,{\scriptsize$\pm$0.4} & \underline{88.6}\,{\scriptsize$\pm$0.2} & 93.2\,{\scriptsize$\pm$0.6} & 92.9\,{\scriptsize$\pm$0.3} & \textbf{89.8}\,{\scriptsize$\pm$0.4} \\
\bottomrule
\end{tabular}
}
\end{table}
\begin{table}[ht]
\centering
\caption{Ablation of the pretraining objective, mean AUROC (\%) scores across evaluation datasets on test samples corrupted with simulated artifacts with low, medium and high severity. Overall = average over corruptions.  SM: JEPA pretrained with spectral masking, SM+FL: pretraining with spectral corruption and image-based frequency reconstruction, SM+FL+PL: pretraining with spectral masking, pixel-based and frequency-based reconstruction. Highest per row in bold, second highest underlined.}
\label{tab:final-ablation-by-severity-means-auc}
\resizebox{\textwidth}{!}{%
\begin{tabular}{llcccccccc}
\toprule
Severity & Mean & MAE & JEPA L1 ($\text{JEPA}^*$) & JEPA Cosine Sim. & SM & PL & SM + FL & SM + FL + PL & \textbf{DecJEPA} \\
\midrule
Low & Attenuation & 87.7\,{\scriptsize$\pm$0.5} & 84.8\,{\scriptsize$\pm$0.4} & 87.3\,{\scriptsize$\pm$0.5} & 87.4\,{\scriptsize$\pm$0.4} & 87.7\,{\scriptsize$\pm$0.5} & 85.9\,{\scriptsize$\pm$0.5} & \underline{89.1}\,{\scriptsize$\pm$0.4} & \textbf{89.4}\,{\scriptsize$\pm$0.4} \\
 & Blur & 85.2\,{\scriptsize$\pm$0.4} & 80.0\,{\scriptsize$\pm$0.5} & 82.1\,{\scriptsize$\pm$0.5} & 83.1\,{\scriptsize$\pm$0.5} & 84.2\,{\scriptsize$\pm$0.4} & 82.7\,{\scriptsize$\pm$0.6} & \underline{86.4}\,{\scriptsize$\pm$0.4} & \textbf{87.0}\,{\scriptsize$\pm$0.5} \\
 & Shadowing & 89.0\,{\scriptsize$\pm$0.4} & 86.0\,{\scriptsize$\pm$0.5} & 87.9\,{\scriptsize$\pm$0.4} & 87.7\,{\scriptsize$\pm$0.4} & 88.6\,{\scriptsize$\pm$0.4} & 87.4\,{\scriptsize$\pm$0.5} & \underline{89.1}\,{\scriptsize$\pm$0.4} & \textbf{89.2}\,{\scriptsize$\pm$0.4} \\
 & Speckle & 89.3\,{\scriptsize$\pm$0.4} & 86.4\,{\scriptsize$\pm$0.5} & 87.9\,{\scriptsize$\pm$0.5} & 87.7\,{\scriptsize$\pm$0.4} & \underline{89.4}\,{\scriptsize$\pm$0.4} & 87.2\,{\scriptsize$\pm$0.5} & \textbf{89.6}\,{\scriptsize$\pm$0.4} & \underline{89.4}\,{\scriptsize$\pm$0.4} \\
 & Overall & 87.8\,{\scriptsize$\pm$0.4} & 84.3\,{\scriptsize$\pm$0.5} & 86.3\,{\scriptsize$\pm$0.4} & 86.5\,{\scriptsize$\pm$0.4} & 87.5\,{\scriptsize$\pm$0.4} & 85.8\,{\scriptsize$\pm$0.5} & \underline{88.5}\,{\scriptsize$\pm$0.4} & \textbf{88.8}\,{\scriptsize$\pm$0.4} \\
\midrule
Med & Attenuation & 84.0\,{\scriptsize$\pm$0.6} & 81.2\,{\scriptsize$\pm$0.4} & 83.2\,{\scriptsize$\pm$0.5} & 83.9\,{\scriptsize$\pm$0.4} & 85.4\,{\scriptsize$\pm$0.5} & 83.4\,{\scriptsize$\pm$0.5} & \underline{87.1}\,{\scriptsize$\pm$0.4} & \textbf{87.6}\,{\scriptsize$\pm$0.4} \\
 & Blur & 81.1\,{\scriptsize$\pm$0.4} & 71.4\,{\scriptsize$\pm$0.6} & 71.1\,{\scriptsize$\pm$0.6} & 80.4\,{\scriptsize$\pm$0.6} & 77.0\,{\scriptsize$\pm$0.5} & 79.3\,{\scriptsize$\pm$0.7} & \underline{82.8}\,{\scriptsize$\pm$0.5} & \textbf{83.6}\,{\scriptsize$\pm$0.6} \\
 & Shadowing & \underline{88.2}\,{\scriptsize$\pm$0.4} & 84.9\,{\scriptsize$\pm$0.4} & 87.2\,{\scriptsize$\pm$0.4} & 86.9\,{\scriptsize$\pm$0.4} & 87.3\,{\scriptsize$\pm$0.4} & 86.5\,{\scriptsize$\pm$0.5} & \textbf{88.3}\,{\scriptsize$\pm$0.4} & \textbf{88.3}\,{\scriptsize$\pm$0.4} \\
 & Speckle & 86.6\,{\scriptsize$\pm$0.4} & 83.0\,{\scriptsize$\pm$0.5} & 83.9\,{\scriptsize$\pm$0.5} & 83.8\,{\scriptsize$\pm$0.6} & 87.0\,{\scriptsize$\pm$0.5} & 84.3\,{\scriptsize$\pm$0.7} & \underline{87.2}\,{\scriptsize$\pm$0.4} & \textbf{87.3}\,{\scriptsize$\pm$0.5} \\
 & Overall & 85.0\,{\scriptsize$\pm$0.5} & 80.1\,{\scriptsize$\pm$0.5} & 81.3\,{\scriptsize$\pm$0.5} & 83.7\,{\scriptsize$\pm$0.5} & 84.2\,{\scriptsize$\pm$0.5} & 83.4\,{\scriptsize$\pm$0.6} & \underline{86.4}\,{\scriptsize$\pm$0.5} & \textbf{86.7}\,{\scriptsize$\pm$0.5} \\
\midrule
High & Attenuation & 80.2\,{\scriptsize$\pm$0.7} & 78.2\,{\scriptsize$\pm$0.5} & 78.4\,{\scriptsize$\pm$0.6} & 79.2\,{\scriptsize$\pm$0.5} & 82.5\,{\scriptsize$\pm$0.5} & 80.7\,{\scriptsize$\pm$0.5} & \underline{84.1}\,{\scriptsize$\pm$0.4} & \textbf{84.8}\,{\scriptsize$\pm$0.4} \\
 & Blur & 75.2\,{\scriptsize$\pm$0.5} & 66.8\,{\scriptsize$\pm$0.6} & 65.9\,{\scriptsize$\pm$0.5} & 74.0\,{\scriptsize$\pm$0.8} & 72.8\,{\scriptsize$\pm$0.6} & 74.0\,{\scriptsize$\pm$0.7} & \underline{78.0}\,{\scriptsize$\pm$0.5} & \textbf{79.0}\,{\scriptsize$\pm$0.5} \\
 & Shadowing & 86.1\,{\scriptsize$\pm$0.5} & 82.7\,{\scriptsize$\pm$0.4} & 85.1\,{\scriptsize$\pm$0.4} & 84.7\,{\scriptsize$\pm$0.4} & 85.5\,{\scriptsize$\pm$0.4} & 84.3\,{\scriptsize$\pm$0.5} & \underline{86.4}\,{\scriptsize$\pm$0.4} & \textbf{86.7}\,{\scriptsize$\pm$0.4} \\
 & Speckle & 82.8\,{\scriptsize$\pm$0.5} & 78.0\,{\scriptsize$\pm$0.5} & 78.8\,{\scriptsize$\pm$0.6} & 79.5\,{\scriptsize$\pm$0.6} & 83.3\,{\scriptsize$\pm$0.5} & 80.3\,{\scriptsize$\pm$0.7} & \underline{83.8}\,{\scriptsize$\pm$0.4} & \textbf{84.0}\,{\scriptsize$\pm$0.6} \\
 & Overall & 81.1\,{\scriptsize$\pm$0.6} & 76.4\,{\scriptsize$\pm$0.5} & 77.0\,{\scriptsize$\pm$0.5} & 79.4\,{\scriptsize$\pm$0.6} & 81.1\,{\scriptsize$\pm$0.5} & 79.9\,{\scriptsize$\pm$0.6} & \underline{83.1}\,{\scriptsize$\pm$0.5} & \textbf{83.6}\,{\scriptsize$\pm$0.5} \\
\bottomrule
\end{tabular}
}
\end{table}

\begin{table}[t]
\centering
\caption{Classification AUROC (\%) scores on test samples corrupted with low severity artifacts (mean over seeds $\pm$ bootstrap std over test-set resamples). Highest per row in bold, second highest underlined.}
\label{tab:final-highlight-by-severity-med-auc}
\resizebox{\textwidth}{!}{%
\begin{tabular}{llccccccc}
\toprule
Corruption & Dataset & TinyUSFM & USFM & D-MAE & $\text{MAE}^*$ & $\text{JEPA}^*$ & \textbf{DecJEPA-T} & \textbf{DecJEPA-S} \\
\midrule
Attenuation & AUL & 79.4\,{\scriptsize$\pm$0.8} & 76.4\,{\scriptsize$\pm$0.8} & 84.6\,{\scriptsize$\pm$0.7} & \underline{86.2}\,{\scriptsize$\pm$0.7} & 85.0\,{\scriptsize$\pm$0.7} & 84.1\,{\scriptsize$\pm$0.4} & \textbf{86.3}\,{\scriptsize$\pm$0.6} \\
 & BUSBRA & 81.1\,{\scriptsize$\pm$0.6} & 78.0\,{\scriptsize$\pm$0.4} & 80.0\,{\scriptsize$\pm$0.6} & \underline{84.5}\,{\scriptsize$\pm$0.7} & 79.5\,{\scriptsize$\pm$0.4} & 82.4\,{\scriptsize$\pm$0.4} & \textbf{85.4}\,{\scriptsize$\pm$0.5} \\
 & TN5000 & 84.5\,{\scriptsize$\pm$0.4} & 89.5\,{\scriptsize$\pm$0.4} & \textbf{91.7}\,{\scriptsize$\pm$0.4} & 89.3\,{\scriptsize$\pm$0.4} & 85.1\,{\scriptsize$\pm$0.5} & 87.5\,{\scriptsize$\pm$0.4} & \underline{90.2}\,{\scriptsize$\pm$0.3} \\
 & MMOTU & 79.5\,{\scriptsize$\pm$0.4} & 75.5\,{\scriptsize$\pm$0.5} & 82.9\,{\scriptsize$\pm$0.4} & \underline{83.8}\,{\scriptsize$\pm$0.4} & 81.8\,{\scriptsize$\pm$0.3} & 83.4\,{\scriptsize$\pm$0.5} & \textbf{88.0}\,{\scriptsize$\pm$0.2} \\
 & BUSI & 87.7\,{\scriptsize$\pm$1.1} & 87.8\,{\scriptsize$\pm$1.1} & \textbf{92.1}\,{\scriptsize$\pm$0.8} & 88.7\,{\scriptsize$\pm$0.6} & 91.1\,{\scriptsize$\pm$0.5} & 90.6\,{\scriptsize$\pm$0.9} & \underline{92.0}\,{\scriptsize$\pm$0.6} \\
 & UF1990 & 88.5\,{\scriptsize$\pm$0.4} & 81.6\,{\scriptsize$\pm$0.9} & 88.2\,{\scriptsize$\pm$0.2} & \underline{90.5}\,{\scriptsize$\pm$0.4} & 89.4\,{\scriptsize$\pm$0.2} & 86.9\,{\scriptsize$\pm$0.7} & \textbf{92.5}\,{\scriptsize$\pm$0.4} \\
\midrule
Blur & AUL & 71.4\,{\scriptsize$\pm$0.3} & 79.9\,{\scriptsize$\pm$1.0} & 72.1\,{\scriptsize$\pm$0.5} & \underline{84.7}\,{\scriptsize$\pm$0.6} & 71.8\,{\scriptsize$\pm$0.4} & 83.7\,{\scriptsize$\pm$0.2} & \textbf{85.2}\,{\scriptsize$\pm$0.7} \\
 & BUSBRA & \underline{83.0}\,{\scriptsize$\pm$0.8} & 77.2\,{\scriptsize$\pm$1.0} & 80.0\,{\scriptsize$\pm$0.7} & 81.3\,{\scriptsize$\pm$0.7} & 78.3\,{\scriptsize$\pm$0.7} & 80.1\,{\scriptsize$\pm$0.4} & \textbf{83.3}\,{\scriptsize$\pm$0.9} \\
 & TN5000 & 74.8\,{\scriptsize$\pm$0.5} & 81.6\,{\scriptsize$\pm$0.1} & \textbf{87.2}\,{\scriptsize$\pm$0.3} & \underline{85.6}\,{\scriptsize$\pm$0.4} & 77.9\,{\scriptsize$\pm$0.4} & 82.8\,{\scriptsize$\pm$0.4} & \textbf{87.2}\,{\scriptsize$\pm$0.3} \\
 & MMOTU & 69.5\,{\scriptsize$\pm$0.4} & 76.0\,{\scriptsize$\pm$0.5} & 74.6\,{\scriptsize$\pm$0.3} & \underline{82.8}\,{\scriptsize$\pm$0.2} & 73.0\,{\scriptsize$\pm$0.4} & 81.2\,{\scriptsize$\pm$0.6} & \textbf{83.7}\,{\scriptsize$\pm$0.4} \\
 & BUSI & 78.6\,{\scriptsize$\pm$1.3} & 89.0\,{\scriptsize$\pm$1.2} & 88.7\,{\scriptsize$\pm$0.9} & 88.9\,{\scriptsize$\pm$0.7} & \textbf{91.4}\,{\scriptsize$\pm$0.5} & 89.2\,{\scriptsize$\pm$0.7} & \underline{91.2}\,{\scriptsize$\pm$0.5} \\
 & UF1990 & 86.2\,{\scriptsize$\pm$0.4} & 88.1\,{\scriptsize$\pm$0.4} & 90.8\,{\scriptsize$\pm$0.3} & 89.1\,{\scriptsize$\pm$0.3} & \underline{92.3}\,{\scriptsize$\pm$0.5} & 87.0\,{\scriptsize$\pm$0.6} & \textbf{92.5}\,{\scriptsize$\pm$0.6} \\
\midrule
Shadowing & AUL & 82.1\,{\scriptsize$\pm$0.7} & 79.2\,{\scriptsize$\pm$0.9} & 83.5\,{\scriptsize$\pm$0.7} & \underline{86.4}\,{\scriptsize$\pm$0.8} & \textbf{87.0}\,{\scriptsize$\pm$0.5} & 84.7\,{\scriptsize$\pm$0.4} & \textbf{87.0}\,{\scriptsize$\pm$0.8} \\
 & BUSBRA & 81.5\,{\scriptsize$\pm$0.7} & 81.5\,{\scriptsize$\pm$0.8} & 81.8\,{\scriptsize$\pm$0.7} & \underline{82.7}\,{\scriptsize$\pm$0.8} & 78.2\,{\scriptsize$\pm$0.7} & 80.5\,{\scriptsize$\pm$0.5} & \textbf{83.3}\,{\scriptsize$\pm$0.6} \\
 & TN5000 & 85.5\,{\scriptsize$\pm$0.3} & \underline{90.8}\,{\scriptsize$\pm$0.5} & \textbf{91.9}\,{\scriptsize$\pm$0.5} & 90.0\,{\scriptsize$\pm$0.4} & 86.1\,{\scriptsize$\pm$0.5} & 88.8\,{\scriptsize$\pm$0.3} & 90.1\,{\scriptsize$\pm$0.3} \\
 & MMOTU & 81.6\,{\scriptsize$\pm$0.4} & 82.9\,{\scriptsize$\pm$0.4} & 84.9\,{\scriptsize$\pm$0.4} & \underline{86.5}\,{\scriptsize$\pm$0.2} & 83.8\,{\scriptsize$\pm$0.4} & 85.1\,{\scriptsize$\pm$0.4} & \textbf{88.3}\,{\scriptsize$\pm$0.2} \\
 & BUSI & 86.7\,{\scriptsize$\pm$1.1} & 90.3\,{\scriptsize$\pm$1.1} & \textbf{93.8}\,{\scriptsize$\pm$0.7} & 90.9\,{\scriptsize$\pm$0.5} & 91.2\,{\scriptsize$\pm$0.5} & 90.5\,{\scriptsize$\pm$0.9} & \underline{93.3}\,{\scriptsize$\pm$0.6} \\
 & UF1990 & 89.5\,{\scriptsize$\pm$0.3} & 91.6\,{\scriptsize$\pm$0.5} & \underline{93.2}\,{\scriptsize$\pm$0.2} & \textbf{94.9}\,{\scriptsize$\pm$0.3} & 92.9\,{\scriptsize$\pm$0.2} & 90.4\,{\scriptsize$\pm$0.4} & 92.8\,{\scriptsize$\pm$0.3} \\
\midrule
Speckle & AUL & 82.3\,{\scriptsize$\pm$0.7} & 80.5\,{\scriptsize$\pm$0.9} & 83.3\,{\scriptsize$\pm$0.5} & \underline{86.9}\,{\scriptsize$\pm$0.7} & 85.8\,{\scriptsize$\pm$0.4} & 84.6\,{\scriptsize$\pm$0.3} & \textbf{87.3}\,{\scriptsize$\pm$0.8} \\
 & BUSBRA & 82.6\,{\scriptsize$\pm$0.7} & 82.5\,{\scriptsize$\pm$1.0} & \textbf{85.2}\,{\scriptsize$\pm$0.6} & 84.4\,{\scriptsize$\pm$0.7} & 80.5\,{\scriptsize$\pm$0.8} & 82.5\,{\scriptsize$\pm$0.6} & \underline{84.7}\,{\scriptsize$\pm$0.7} \\
 & TN5000 & 85.5\,{\scriptsize$\pm$0.4} & \underline{90.9}\,{\scriptsize$\pm$0.4} & \textbf{92.1}\,{\scriptsize$\pm$0.4} & 90.1\,{\scriptsize$\pm$0.3} & 86.3\,{\scriptsize$\pm$0.4} & 89.3\,{\scriptsize$\pm$0.3} & 90.4\,{\scriptsize$\pm$0.4} \\
 & MMOTU & 82.2\,{\scriptsize$\pm$0.3} & 83.0\,{\scriptsize$\pm$0.4} & 84.6\,{\scriptsize$\pm$0.4} & \underline{86.2}\,{\scriptsize$\pm$0.2} & 83.9\,{\scriptsize$\pm$0.5} & 85.3\,{\scriptsize$\pm$0.3} & \textbf{88.5}\,{\scriptsize$\pm$0.2} \\
 & BUSI & 88.1\,{\scriptsize$\pm$1.0} & 90.1\,{\scriptsize$\pm$1.0} & \underline{92.2}\,{\scriptsize$\pm$0.6} & 91.1\,{\scriptsize$\pm$0.5} & 91.5\,{\scriptsize$\pm$0.7} & 90.8\,{\scriptsize$\pm$0.7} & \textbf{93.0}\,{\scriptsize$\pm$0.6} \\
 & UF1990 & 90.5\,{\scriptsize$\pm$0.3} & 92.4\,{\scriptsize$\pm$0.4} & \underline{93.6}\,{\scriptsize$\pm$0.3} & \textbf{95.1}\,{\scriptsize$\pm$0.3} & 92.7\,{\scriptsize$\pm$0.3} & 90.7\,{\scriptsize$\pm$0.4} & 91.9\,{\scriptsize$\pm$0.3} \\
\bottomrule
\end{tabular}
}
\end{table}

\begin{table}[ht]
\centering
\caption{Classification AUROC (\%) scores on test sets corrupted with medium severity artifacts (mean over seeds $\pm$ bootstrap std over test-set resamples). Highest per row in bold, second highest underlined.}
\label{tab:final-highlight-by-severity-low-auc}
\resizebox{\textwidth}{!}{%
\begin{tabular}{llccccccc}
\toprule
Corruption & Dataset & TinyUSFM & USFM & D-MAE & $\text{MAE}^*$ & $\text{JEPA}^*$ & \textbf{DecJEPA-T} & \textbf{DecJEPA-S} \\
\midrule
Attenuation & AUL & 74.7\,{\scriptsize$\pm$1.0} & 71.4\,{\scriptsize$\pm$1.2} & \underline{83.8}\,{\scriptsize$\pm$0.6} & \textbf{84.3}\,{\scriptsize$\pm$0.9} & 81.2\,{\scriptsize$\pm$0.6} & 82.6\,{\scriptsize$\pm$0.3} & 83.3\,{\scriptsize$\pm$0.5} \\
 & BUSBRA & 80.4\,{\scriptsize$\pm$0.5} & 75.0\,{\scriptsize$\pm$0.4} & 75.5\,{\scriptsize$\pm$0.7} & \underline{82.9}\,{\scriptsize$\pm$0.6} & 78.4\,{\scriptsize$\pm$0.3} & 81.4\,{\scriptsize$\pm$0.3} & \textbf{84.8}\,{\scriptsize$\pm$0.4} \\
 & TN5000 & 81.8\,{\scriptsize$\pm$0.5} & 84.4\,{\scriptsize$\pm$0.4} & \textbf{89.0}\,{\scriptsize$\pm$0.3} & 86.9\,{\scriptsize$\pm$0.5} & 82.7\,{\scriptsize$\pm$0.5} & 84.3\,{\scriptsize$\pm$0.5} & \underline{88.3}\,{\scriptsize$\pm$0.3} \\
 & MMOTU & 74.6\,{\scriptsize$\pm$0.5} & 68.4\,{\scriptsize$\pm$0.5} & 78.2\,{\scriptsize$\pm$0.4} & 80.2\,{\scriptsize$\pm$0.4} & 77.6\,{\scriptsize$\pm$0.3} & \underline{80.5}\,{\scriptsize$\pm$0.6} & \textbf{85.1}\,{\scriptsize$\pm$0.3} \\
 & BUSI & 84.9\,{\scriptsize$\pm$1.4} & 81.7\,{\scriptsize$\pm$1.1} & 88.3\,{\scriptsize$\pm$1.2} & 84.9\,{\scriptsize$\pm$0.8} & \underline{89.7}\,{\scriptsize$\pm$0.7} & 88.3\,{\scriptsize$\pm$1.0} & \textbf{89.9}\,{\scriptsize$\pm$0.7} \\
 & UF1990 & \underline{87.4}\,{\scriptsize$\pm$0.4} & 70.0\,{\scriptsize$\pm$1.1} & 82.2\,{\scriptsize$\pm$0.4} & 81.0\,{\scriptsize$\pm$0.7} & 80.4\,{\scriptsize$\pm$0.4} & 83.3\,{\scriptsize$\pm$0.4} & \textbf{91.3}\,{\scriptsize$\pm$0.6} \\
\midrule
Blur & AUL & 68.0\,{\scriptsize$\pm$0.7} & 78.1\,{\scriptsize$\pm$1.0} & 70.5\,{\scriptsize$\pm$0.6} & 81.7\,{\scriptsize$\pm$0.7} & 66.9\,{\scriptsize$\pm$0.5} & \underline{82.0}\,{\scriptsize$\pm$0.3} & \textbf{87.2}\,{\scriptsize$\pm$0.6} \\
 & BUSBRA & \underline{80.4}\,{\scriptsize$\pm$0.9} & 72.7\,{\scriptsize$\pm$0.5} & 74.0\,{\scriptsize$\pm$1.1} & 74.5\,{\scriptsize$\pm$0.7} & 73.5\,{\scriptsize$\pm$0.5} & 78.8\,{\scriptsize$\pm$0.6} & \textbf{80.8}\,{\scriptsize$\pm$0.9} \\
 & TN5000 & 67.9\,{\scriptsize$\pm$0.5} & 79.6\,{\scriptsize$\pm$0.2} & 75.5\,{\scriptsize$\pm$0.4} & \underline{81.6}\,{\scriptsize$\pm$0.2} & 69.0\,{\scriptsize$\pm$0.5} & 77.7\,{\scriptsize$\pm$0.4} & \textbf{83.4}\,{\scriptsize$\pm$0.4} \\
 & MMOTU & 62.6\,{\scriptsize$\pm$0.3} & 73.1\,{\scriptsize$\pm$0.4} & 70.8\,{\scriptsize$\pm$0.5} & \underline{76.8}\,{\scriptsize$\pm$0.2} & 64.1\,{\scriptsize$\pm$0.4} & 75.4\,{\scriptsize$\pm$0.7} & \textbf{79.0}\,{\scriptsize$\pm$0.6} \\
 & BUSI & 79.8\,{\scriptsize$\pm$1.2} & 85.4\,{\scriptsize$\pm$1.4} & 83.7\,{\scriptsize$\pm$1.2} & 83.7\,{\scriptsize$\pm$0.6} & 86.1\,{\scriptsize$\pm$0.7} & \underline{86.3}\,{\scriptsize$\pm$1.0} & \textbf{88.3}\,{\scriptsize$\pm$0.9} \\
 & UF1990 & 84.4\,{\scriptsize$\pm$0.5} & 74.1\,{\scriptsize$\pm$0.9} & 81.9\,{\scriptsize$\pm$0.8} & \textbf{89.5}\,{\scriptsize$\pm$0.5} & 78.3\,{\scriptsize$\pm$0.9} & 79.4\,{\scriptsize$\pm$0.9} & \underline{87.8}\,{\scriptsize$\pm$0.6} \\
\midrule
Shadowing & AUL & 81.4\,{\scriptsize$\pm$0.7} & 77.7\,{\scriptsize$\pm$0.8} & 83.5\,{\scriptsize$\pm$0.7} & 86.1\,{\scriptsize$\pm$0.8} & \textbf{86.7}\,{\scriptsize$\pm$0.5} & 84.5\,{\scriptsize$\pm$0.4} & \underline{86.3}\,{\scriptsize$\pm$0.7} \\
 & BUSBRA & \underline{80.6}\,{\scriptsize$\pm$0.7} & 78.0\,{\scriptsize$\pm$0.7} & 78.6\,{\scriptsize$\pm$0.6} & \textbf{80.9}\,{\scriptsize$\pm$0.7} & 75.9\,{\scriptsize$\pm$0.7} & 78.4\,{\scriptsize$\pm$0.5} & \textbf{80.9}\,{\scriptsize$\pm$0.5} \\
 & TN5000 & 84.5\,{\scriptsize$\pm$0.2} & \underline{90.1}\,{\scriptsize$\pm$0.6} & \textbf{90.7}\,{\scriptsize$\pm$0.4} & 89.4\,{\scriptsize$\pm$0.4} & 85.4\,{\scriptsize$\pm$0.5} & 87.6\,{\scriptsize$\pm$0.3} & 89.4\,{\scriptsize$\pm$0.3} \\
 & MMOTU & 80.7\,{\scriptsize$\pm$0.4} & 80.9\,{\scriptsize$\pm$0.4} & 83.7\,{\scriptsize$\pm$0.3} & \underline{85.9}\,{\scriptsize$\pm$0.2} & 82.3\,{\scriptsize$\pm$0.4} & 84.0\,{\scriptsize$\pm$0.4} & \textbf{87.4}\,{\scriptsize$\pm$0.2} \\
 & BUSI & 85.4\,{\scriptsize$\pm$1.2} & 88.4\,{\scriptsize$\pm$1.3} & \underline{92.1}\,{\scriptsize$\pm$1.1} & 90.0\,{\scriptsize$\pm$0.6} & 89.8\,{\scriptsize$\pm$0.6} & 90.0\,{\scriptsize$\pm$0.9} & \textbf{92.4}\,{\scriptsize$\pm$0.6} \\
 & UF1990 & 88.8\,{\scriptsize$\pm$0.3} & 90.6\,{\scriptsize$\pm$0.6} & 92.4\,{\scriptsize$\pm$0.1} & \textbf{94.1}\,{\scriptsize$\pm$0.2} & 92.1\,{\scriptsize$\pm$0.2} & 89.4\,{\scriptsize$\pm$0.4} & \underline{92.7}\,{\scriptsize$\pm$0.3} \\
\midrule
Speckle & AUL & 81.2\,{\scriptsize$\pm$0.7} & 79.9\,{\scriptsize$\pm$0.8} & 81.8\,{\scriptsize$\pm$0.5} & \textbf{84.6}\,{\scriptsize$\pm$0.5} & \underline{82.5}\,{\scriptsize$\pm$0.6} & 80.5\,{\scriptsize$\pm$0.3} & 82.4\,{\scriptsize$\pm$0.7} \\
 & BUSBRA & 81.3\,{\scriptsize$\pm$0.6} & 82.1\,{\scriptsize$\pm$0.8} & \textbf{86.2}\,{\scriptsize$\pm$0.7} & 83.1\,{\scriptsize$\pm$0.8} & 80.6\,{\scriptsize$\pm$0.9} & 81.8\,{\scriptsize$\pm$0.7} & \underline{84.8}\,{\scriptsize$\pm$0.8} \\
 & TN5000 & 82.5\,{\scriptsize$\pm$0.4} & \underline{88.0}\,{\scriptsize$\pm$0.5} & \textbf{90.3}\,{\scriptsize$\pm$0.4} & 85.8\,{\scriptsize$\pm$0.3} & 80.5\,{\scriptsize$\pm$0.4} & 85.5\,{\scriptsize$\pm$0.4} & 87.2\,{\scriptsize$\pm$0.4} \\
 & MMOTU & 80.8\,{\scriptsize$\pm$0.4} & 81.2\,{\scriptsize$\pm$0.6} & 83.9\,{\scriptsize$\pm$0.5} & \underline{85.1}\,{\scriptsize$\pm$0.3} & 81.9\,{\scriptsize$\pm$0.5} & 83.0\,{\scriptsize$\pm$0.4} & \textbf{86.8}\,{\scriptsize$\pm$0.3} \\
 & BUSI & 86.3\,{\scriptsize$\pm$0.9} & 88.7\,{\scriptsize$\pm$1.1} & 91.1\,{\scriptsize$\pm$0.8} & 87.1\,{\scriptsize$\pm$0.5} & \underline{91.2}\,{\scriptsize$\pm$0.4} & 90.1\,{\scriptsize$\pm$0.7} & \textbf{92.8}\,{\scriptsize$\pm$0.7} \\
 & UF1990 & 90.6\,{\scriptsize$\pm$0.3} & 91.5\,{\scriptsize$\pm$0.4} & \underline{93.3}\,{\scriptsize$\pm$0.3} & \textbf{94.2}\,{\scriptsize$\pm$0.3} & 89.4\,{\scriptsize$\pm$0.5} & 88.8\,{\scriptsize$\pm$0.5} & 90.1\,{\scriptsize$\pm$0.4} \\
\bottomrule
\end{tabular}
}
\end{table}

\begin{table}[ht]
\centering
\caption{Classification AUROC (\%) scores on test sets corrupted with high severity artifacts (mean over seeds $\pm$ bootstrap std over test-set resamples). Highest per row in bold, second highest underlined.}
\label{tab:final-highlight-by-severity-high-auc}
\resizebox{\textwidth}{!}{%
\begin{tabular}{llccccccc}
\toprule
Corruption & Dataset & TinyUSFM & USFM & D-MAE & $\text{MAE}^*$ & $\text{JEPA}^*$ & \textbf{DecJEPA-T} & \textbf{DecJEPA-S} \\
\midrule
Attenuation & AUL & 73.5\,{\scriptsize$\pm$0.7} & 66.7\,{\scriptsize$\pm$1.0} & \textbf{82.8}\,{\scriptsize$\pm$0.6} & \underline{82.2}\,{\scriptsize$\pm$0.9} & 77.4\,{\scriptsize$\pm$0.3} & 81.6\,{\scriptsize$\pm$0.4} & 80.2\,{\scriptsize$\pm$0.4} \\
 & BUSBRA & 79.1\,{\scriptsize$\pm$0.5} & 73.0\,{\scriptsize$\pm$0.4} & 72.6\,{\scriptsize$\pm$0.7} & \underline{80.6}\,{\scriptsize$\pm$0.6} & 78.0\,{\scriptsize$\pm$0.3} & 79.0\,{\scriptsize$\pm$0.2} & \textbf{83.5}\,{\scriptsize$\pm$0.3} \\
 & TN5000 & 79.4\,{\scriptsize$\pm$0.6} & 78.0\,{\scriptsize$\pm$0.5} & \underline{85.1}\,{\scriptsize$\pm$0.2} & 83.4\,{\scriptsize$\pm$0.6} & 79.8\,{\scriptsize$\pm$0.5} & 81.2\,{\scriptsize$\pm$0.6} & \textbf{85.6}\,{\scriptsize$\pm$0.3} \\
 & MMOTU & 70.9\,{\scriptsize$\pm$0.6} & 63.1\,{\scriptsize$\pm$0.4} & 74.1\,{\scriptsize$\pm$0.5} & 75.9\,{\scriptsize$\pm$0.4} & 74.1\,{\scriptsize$\pm$0.4} & \underline{77.4}\,{\scriptsize$\pm$0.6} & \textbf{81.5}\,{\scriptsize$\pm$0.4} \\
 & BUSI & 82.9\,{\scriptsize$\pm$1.4} & 77.2\,{\scriptsize$\pm$1.1} & 84.2\,{\scriptsize$\pm$1.3} & 81.4\,{\scriptsize$\pm$1.1} & \textbf{88.3}\,{\scriptsize$\pm$0.9} & 85.5\,{\scriptsize$\pm$1.1} & \underline{87.8}\,{\scriptsize$\pm$0.8} \\
 & UF1990 & \underline{85.4}\,{\scriptsize$\pm$0.6} & 61.5\,{\scriptsize$\pm$1.1} & 81.0\,{\scriptsize$\pm$0.5} & 74.9\,{\scriptsize$\pm$0.9} & 74.6\,{\scriptsize$\pm$0.6} & 77.3\,{\scriptsize$\pm$0.2} & \textbf{87.8}\,{\scriptsize$\pm$0.7} \\
\midrule
Blur & AUL & 67.8\,{\scriptsize$\pm$0.6} & 76.5\,{\scriptsize$\pm$0.9} & 71.5\,{\scriptsize$\pm$0.5} & 78.8\,{\scriptsize$\pm$0.4} & 69.4\,{\scriptsize$\pm$0.4} & \underline{80.9}\,{\scriptsize$\pm$0.4} & \textbf{83.4}\,{\scriptsize$\pm$0.6} \\
 & BUSBRA & \textbf{79.5}\,{\scriptsize$\pm$0.9} & 63.9\,{\scriptsize$\pm$0.3} & 75.4\,{\scriptsize$\pm$0.8} & 68.5\,{\scriptsize$\pm$0.5} & 69.9\,{\scriptsize$\pm$0.5} & 73.3\,{\scriptsize$\pm$0.7} & \underline{75.7}\,{\scriptsize$\pm$0.7} \\
 & TN5000 & 64.5\,{\scriptsize$\pm$0.5} & 70.9\,{\scriptsize$\pm$0.1} & 69.1\,{\scriptsize$\pm$0.4} & \underline{73.4}\,{\scriptsize$\pm$0.5} & 63.7\,{\scriptsize$\pm$0.8} & 72.1\,{\scriptsize$\pm$0.5} & \textbf{79.8}\,{\scriptsize$\pm$0.2} \\
 & MMOTU & 60.1\,{\scriptsize$\pm$0.4} & \underline{71.7}\,{\scriptsize$\pm$0.4} & 67.4\,{\scriptsize$\pm$0.6} & 70.7\,{\scriptsize$\pm$0.4} & 59.4\,{\scriptsize$\pm$0.3} & 69.3\,{\scriptsize$\pm$0.7} & \textbf{73.5}\,{\scriptsize$\pm$0.7} \\
 & BUSI & 76.6\,{\scriptsize$\pm$1.2} & \underline{83.4}\,{\scriptsize$\pm$1.0} & 80.9\,{\scriptsize$\pm$0.7} & 80.6\,{\scriptsize$\pm$0.8} & 82.1\,{\scriptsize$\pm$0.6} & 82.0\,{\scriptsize$\pm$0.8} & \textbf{83.7}\,{\scriptsize$\pm$1.0} \\
 & UF1990 & \underline{83.5}\,{\scriptsize$\pm$0.5} & 55.5\,{\scriptsize$\pm$1.1} & 79.9\,{\scriptsize$\pm$0.8} & \textbf{86.8}\,{\scriptsize$\pm$0.5} & 71.9\,{\scriptsize$\pm$0.8} & 76.0\,{\scriptsize$\pm$0.9} & 82.2\,{\scriptsize$\pm$0.7} \\
\midrule
Shadowing & AUL & 81.0\,{\scriptsize$\pm$0.8} & 76.8\,{\scriptsize$\pm$0.7} & 83.1\,{\scriptsize$\pm$0.7} & \textbf{86.0}\,{\scriptsize$\pm$0.8} & \textbf{86.0}\,{\scriptsize$\pm$0.5} & 83.6\,{\scriptsize$\pm$0.4} & \underline{84.8}\,{\scriptsize$\pm$0.7} \\
 & BUSBRA & \textbf{78.6}\,{\scriptsize$\pm$0.7} & 74.8\,{\scriptsize$\pm$0.8} & 74.6\,{\scriptsize$\pm$0.4} & \underline{78.3}\,{\scriptsize$\pm$0.8} & 72.8\,{\scriptsize$\pm$0.6} & 75.8\,{\scriptsize$\pm$0.4} & \underline{78.3}\,{\scriptsize$\pm$0.5} \\
 & TN5000 & 82.4\,{\scriptsize$\pm$0.3} & 86.7\,{\scriptsize$\pm$0.6} & \textbf{87.8}\,{\scriptsize$\pm$0.3} & 87.5\,{\scriptsize$\pm$0.6} & 83.5\,{\scriptsize$\pm$0.5} & 85.1\,{\scriptsize$\pm$0.2} & \underline{87.6}\,{\scriptsize$\pm$0.3} \\
 & MMOTU & 77.5\,{\scriptsize$\pm$0.4} & 77.5\,{\scriptsize$\pm$0.4} & 80.6\,{\scriptsize$\pm$0.3} & \underline{83.7}\,{\scriptsize$\pm$0.3} & 79.6\,{\scriptsize$\pm$0.2} & 81.8\,{\scriptsize$\pm$0.5} & \textbf{86.2}\,{\scriptsize$\pm$0.2} \\
 & BUSI & 83.2\,{\scriptsize$\pm$1.5} & 83.1\,{\scriptsize$\pm$1.7} & 86.9\,{\scriptsize$\pm$1.7} & 86.1\,{\scriptsize$\pm$0.9} & \underline{88.6}\,{\scriptsize$\pm$0.7} & 87.9\,{\scriptsize$\pm$0.9} & \textbf{89.5}\,{\scriptsize$\pm$0.9} \\
 & UF1990 & 87.7\,{\scriptsize$\pm$0.3} & 87.3\,{\scriptsize$\pm$0.7} & 90.5\,{\scriptsize$\pm$0.1} & \underline{92.1}\,{\scriptsize$\pm$0.2} & 89.8\,{\scriptsize$\pm$0.2} & 88.0\,{\scriptsize$\pm$0.3} & \textbf{92.3}\,{\scriptsize$\pm$0.2} \\
\midrule
Speckle & AUL & 80.0\,{\scriptsize$\pm$0.8} & 78.8\,{\scriptsize$\pm$0.7} & 80.2\,{\scriptsize$\pm$0.6} & \textbf{83.1}\,{\scriptsize$\pm$0.6} & \underline{80.7}\,{\scriptsize$\pm$0.6} & 80.1\,{\scriptsize$\pm$0.3} & 79.1\,{\scriptsize$\pm$0.8} \\
 & BUSBRA & 80.0\,{\scriptsize$\pm$0.5} & 78.9\,{\scriptsize$\pm$0.8} & \underline{83.1}\,{\scriptsize$\pm$0.8} & 81.2\,{\scriptsize$\pm$1.0} & 79.5\,{\scriptsize$\pm$1.0} & 80.9\,{\scriptsize$\pm$0.7} & \textbf{84.2}\,{\scriptsize$\pm$0.8} \\
 & TN5000 & 77.5\,{\scriptsize$\pm$0.4} & \underline{82.8}\,{\scriptsize$\pm$0.5} & \textbf{87.1}\,{\scriptsize$\pm$0.5} & 79.4\,{\scriptsize$\pm$0.4} & 72.7\,{\scriptsize$\pm$0.4} & 79.2\,{\scriptsize$\pm$0.5} & 82.0\,{\scriptsize$\pm$0.6} \\
 & MMOTU & 78.1\,{\scriptsize$\pm$0.4} & 77.7\,{\scriptsize$\pm$0.6} & 81.8\,{\scriptsize$\pm$0.5} & \underline{83.2}\,{\scriptsize$\pm$0.3} & 78.8\,{\scriptsize$\pm$0.6} & 80.0\,{\scriptsize$\pm$0.3} & \textbf{83.4}\,{\scriptsize$\pm$0.4} \\
 & BUSI & 82.4\,{\scriptsize$\pm$0.9} & 83.9\,{\scriptsize$\pm$1.2} & 85.6\,{\scriptsize$\pm$1.0} & 82.6\,{\scriptsize$\pm$0.6} & \underline{88.6}\,{\scriptsize$\pm$0.4} & 88.4\,{\scriptsize$\pm$0.8} & \textbf{90.4}\,{\scriptsize$\pm$0.8} \\
 & UF1990 & 89.5\,{\scriptsize$\pm$0.4} & 89.8\,{\scriptsize$\pm$0.4} & \underline{91.1}\,{\scriptsize$\pm$0.2} & \textbf{92.8}\,{\scriptsize$\pm$0.3} & 83.9\,{\scriptsize$\pm$0.6} & 86.6\,{\scriptsize$\pm$0.5} & 88.5\,{\scriptsize$\pm$0.5} \\
\bottomrule
\end{tabular}
}
\end{table}

\begin{table}[t]
\centering
\caption{Mean classification AUROC (\%) scores on test sets corrupted with low, medium and high severity artifacts, averaged across datasets. Overall = average over corruption types. Highest per row in bold, second highest underlined.}
\label{tab:final-highlight-by-severity-means-auc}
\resizebox{\textwidth}{!}{%
\begin{tabular}{llccccccc}
\toprule
Severity & Mean & TinyUSFM & USFM & D-MAE & $\text{MAE}^*$ & $\text{JEPA}^*$ & \textbf{DecJEPA-T} & \textbf{DecJEPA-S} \\
\midrule
Low & Attenuation & 83.8\,{\scriptsize$\pm$0.5} & 83.4\,{\scriptsize$\pm$0.6} & 87.6\,{\scriptsize$\pm$0.4} & \underline{87.7}\,{\scriptsize$\pm$0.5} & 84.8\,{\scriptsize$\pm$0.4} & 86.0\,{\scriptsize$\pm$0.5} & \textbf{89.4}\,{\scriptsize$\pm$0.4} \\
 & Blur & 77.1\,{\scriptsize$\pm$0.5} & 81.4\,{\scriptsize$\pm$0.5} & 83.9\,{\scriptsize$\pm$0.4} & \underline{85.2}\,{\scriptsize$\pm$0.4} & 80.0\,{\scriptsize$\pm$0.5} & 83.3\,{\scriptsize$\pm$0.5} & \textbf{87.0}\,{\scriptsize$\pm$0.5} \\
 & Shadowing & 84.8\,{\scriptsize$\pm$0.4} & 87.5\,{\scriptsize$\pm$0.6} & \underline{89.1}\,{\scriptsize$\pm$0.5} & 89.0\,{\scriptsize$\pm$0.4} & 86.0\,{\scriptsize$\pm$0.5} & 87.0\,{\scriptsize$\pm$0.4} & \textbf{89.2}\,{\scriptsize$\pm$0.4} \\
 & Speckle & 85.3\,{\scriptsize$\pm$0.5} & 87.9\,{\scriptsize$\pm$0.6} & \textbf{89.6}\,{\scriptsize$\pm$0.4} & 89.3\,{\scriptsize$\pm$0.4} & 86.4\,{\scriptsize$\pm$0.5} & 87.6\,{\scriptsize$\pm$0.4} & \underline{89.4}\,{\scriptsize$\pm$0.4} \\
 & Overall & 82.8\,{\scriptsize$\pm$0.5} & 85.1\,{\scriptsize$\pm$0.5} & 87.5\,{\scriptsize$\pm$0.4} & \underline{87.8}\,{\scriptsize$\pm$0.4} & 84.3\,{\scriptsize$\pm$0.5} & 86.0\,{\scriptsize$\pm$0.4} & \textbf{88.8}\,{\scriptsize$\pm$0.4} \\
\midrule
Med & Attenuation & 81.1\,{\scriptsize$\pm$0.6} & 77.2\,{\scriptsize$\pm$0.6} & 83.8\,{\scriptsize$\pm$0.5} & \underline{84.0}\,{\scriptsize$\pm$0.6} & 81.2\,{\scriptsize$\pm$0.4} & 83.2\,{\scriptsize$\pm$0.5} & \textbf{87.6}\,{\scriptsize$\pm$0.4} \\
 & Blur & 72.4\,{\scriptsize$\pm$0.6} & 76.9\,{\scriptsize$\pm$0.5} & 75.8\,{\scriptsize$\pm$0.7} & \underline{81.1}\,{\scriptsize$\pm$0.4} & 71.4\,{\scriptsize$\pm$0.6} & 78.6\,{\scriptsize$\pm$0.6} & \textbf{83.6}\,{\scriptsize$\pm$0.6} \\
 & Shadowing & 83.9\,{\scriptsize$\pm$0.4} & 86.0\,{\scriptsize$\pm$0.6} & 87.7\,{\scriptsize$\pm$0.4} & \underline{88.2}\,{\scriptsize$\pm$0.4} & 84.9\,{\scriptsize$\pm$0.4} & 85.9\,{\scriptsize$\pm$0.4} & \textbf{88.3}\,{\scriptsize$\pm$0.4} \\
 & Speckle & 83.5\,{\scriptsize$\pm$0.5} & 86.1\,{\scriptsize$\pm$0.6} & \textbf{88.7}\,{\scriptsize$\pm$0.5} & 86.6\,{\scriptsize$\pm$0.4} & 83.0\,{\scriptsize$\pm$0.5} & 85.1\,{\scriptsize$\pm$0.4} & \underline{87.3}\,{\scriptsize$\pm$0.5} \\
 & Overall & 80.2\,{\scriptsize$\pm$0.5} & 81.6\,{\scriptsize$\pm$0.6} & 84.0\,{\scriptsize$\pm$0.5} & \underline{85.0}\,{\scriptsize$\pm$0.5} & 80.1\,{\scriptsize$\pm$0.5} & 83.2\,{\scriptsize$\pm$0.5} & \textbf{86.7}\,{\scriptsize$\pm$0.5} \\
\midrule
High & Attenuation & 78.8\,{\scriptsize$\pm$0.6} & 71.5\,{\scriptsize$\pm$0.6} & \underline{80.6}\,{\scriptsize$\pm$0.5} & 80.2\,{\scriptsize$\pm$0.7} & 78.2\,{\scriptsize$\pm$0.5} & 79.9\,{\scriptsize$\pm$0.5} & \textbf{84.8}\,{\scriptsize$\pm$0.4} \\
 & Blur & 70.2\,{\scriptsize$\pm$0.6} & 68.6\,{\scriptsize$\pm$0.4} & 72.4\,{\scriptsize$\pm$0.6} & \underline{75.2}\,{\scriptsize$\pm$0.5} & 66.8\,{\scriptsize$\pm$0.6} & 73.6\,{\scriptsize$\pm$0.7} & \textbf{79.0}\,{\scriptsize$\pm$0.5} \\
 & Shadowing & 81.9\,{\scriptsize$\pm$0.5} & 82.7\,{\scriptsize$\pm$0.7} & 84.7\,{\scriptsize$\pm$0.4} & \underline{86.1}\,{\scriptsize$\pm$0.5} & 82.7\,{\scriptsize$\pm$0.4} & 83.7\,{\scriptsize$\pm$0.3} & \textbf{86.7}\,{\scriptsize$\pm$0.4} \\
 & Speckle & 80.4\,{\scriptsize$\pm$0.5} & 82.4\,{\scriptsize$\pm$0.6} & \textbf{85.8}\,{\scriptsize$\pm$0.5} & 82.8\,{\scriptsize$\pm$0.5} & 78.0\,{\scriptsize$\pm$0.5} & 81.4\,{\scriptsize$\pm$0.5} & \underline{84.0}\,{\scriptsize$\pm$0.6} \\
 & Overall & 77.8\,{\scriptsize$\pm$0.5} & 76.3\,{\scriptsize$\pm$0.6} & 80.9\,{\scriptsize$\pm$0.5} & \underline{81.1}\,{\scriptsize$\pm$0.6} & 76.4\,{\scriptsize$\pm$0.5} & 79.7\,{\scriptsize$\pm$0.5} & \textbf{83.6}\,{\scriptsize$\pm$0.5} \\
\bottomrule
\end{tabular}
}
\end{table}

\end{document}